\documentclass[a4paper,num-refs,gigabyte]{oup-contemporary}

\journal{gigabyte}

\usepackage{graphicx}
\usepackage{wrapfig}
\usepackage{needspace}
\usepackage{amsmath,amssymb}

\makeatletter
\newcommand{\finishwrapfigure}{%
  \par
  \ifnum\c@WF@wrappedlines>\@ne
    \vspace*{\dimexpr\numexpr\c@WF@wrappedlines-1\relax\baselineskip\relax}%
  \fi
  \WFclear
  \addvspace{\intextsep}%
}
\makeatother
\usepackage{siunitx}
\usepackage{eso-pic}
\usepackage{tcolorbox}
\usepackage{indentfirst}
\usepackage[normalem]{ulem}

\definecolor{paperbackground}{HTML}{FBFCFC}
\AtBeginDocument{\pagecolor{paperbackground}}

\RenewEnviron{abstract}{%
  \begin{tcolorbox}[
    colback=jcolour!9,
    colframe=jcolour!28,
    boxrule=0.35pt,
    arc=6pt,
    outer arc=6pt,
    boxsep=0pt,
    left=11pt,
    right=11pt,
    top=10pt,
    bottom=10pt,
    before skip=0pt,
    after skip=10pt
  ]
    \fontsize{8pt}{11pt}\selectfont
    \setlength{\parindent}{12pt}%
    \setlength{\parskip}{0pt}%
    \noindent\textcolor{jcolour}{\color{jcolour}Abstract.}\hspace{0.55em}%
    \BODY\par
  \end{tcolorbox}%
}

\ifPDFTeX
  \newcommand{\TencentTitleFont}{\bfseries}
  \newcommand{\welaRefGlyph}[1]{#1}
\else
  \usepackage{fontspec}
  \newfontfamily{\TencentTitleFont}[Path=./]{TencentSansW7.ttf}
  \newfontfamily{\welaRefFont}{lmroman10-regular.otf}
  \DeclareTextFontCommand{\welaRefGlyph}{\welaRefFont}
\fi

\renewcommand{\thesection}{\arabic{section}}
\renewcommand{\thesubsection}{\arabic{section}.\arabic{subsection}}
\titleformat{\section}{\fontsize{10pt}{12pt}\bfseries\color{jcolour}}{\thesection.}{0.6em}{}
\titlespacing*{\section}{0pt}{8pt}{4pt}
\titleformat{\subsection}{\fontsize{8.5pt}{11pt}\bfseries\color{jcolour}}{\thesubsection}{0.6em}{}

\title{{\fontsize{13pt}{17pt}\selectfont\TencentTitleFont WeLA: Everything as Evidence for Local Personal Agents}\\[7pt]
{\color{jcolour}\fontsize{10pt}{14pt}\selectfont Exploring On-Device Personal Context Understanding for XiaoWei-Like Assistants}}

\newcommand{\wechatteamauthor}{%
  {\raggedright
  \raisebox{-0.42\height}{\includegraphics[height=26pt]{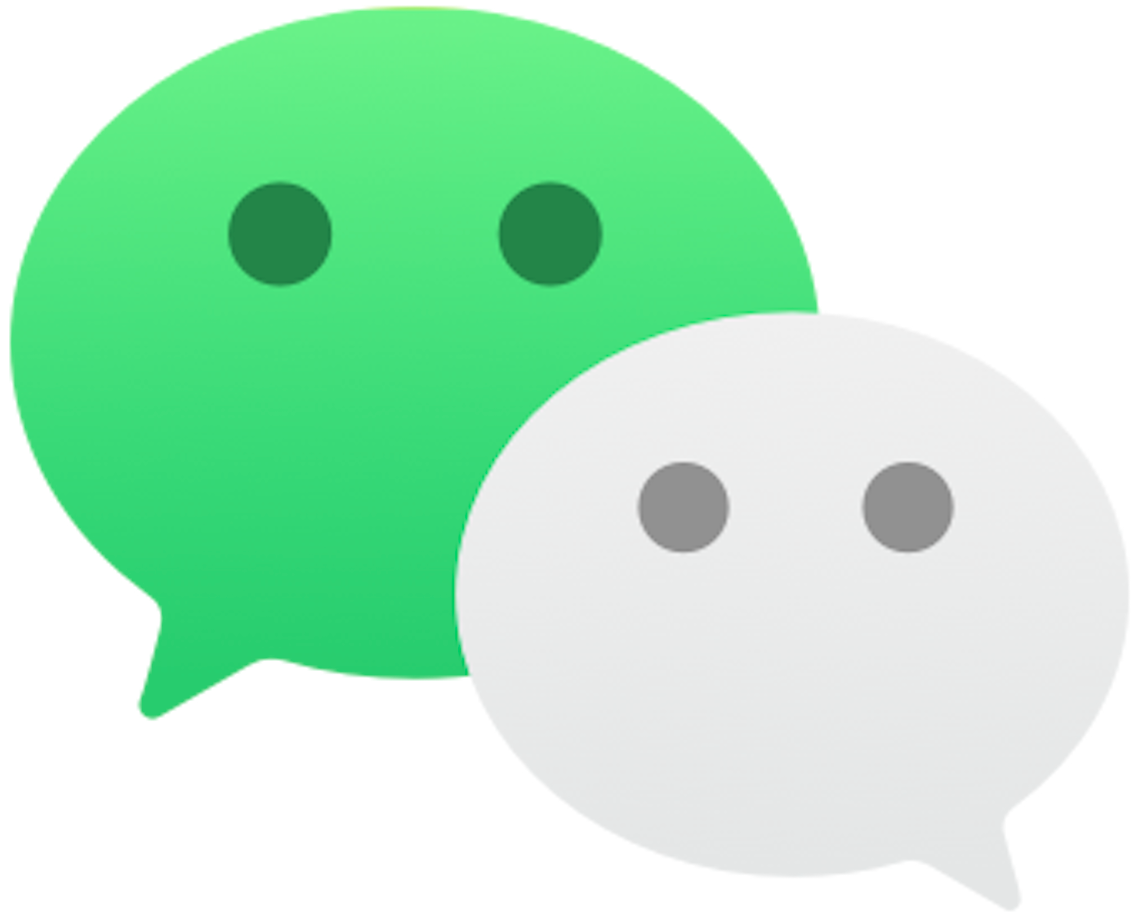}}%
  \hspace{0.7em}%
  {\fontsize{13pt}{17pt}\selectfont\TencentTitleFont WeChat AI}%
  \par}%
}

\newcommand{\welahuggingfaceurl}{https://huggingface.co/tencent}
\newcommand{\welagithuburl}{https://github.com/Tencent}
\newcommand{\welaauthorblock}{%
  \begin{center}
    {\fontsize{9.2pt}{12pt}\selectfont
      Zhiqiang Yuan$^{1,\clubsuit,\dagger}$, Jinzhe Liu$^{2,\clubsuit}$, Liwei Yang$^{1,\clubsuit}$,
      Yang Liu$^{1,\clubsuit}$, Qiwei Yan$^{2,\clubsuit}$, Zhongyan Hou$^{2,\clubsuit}$,\\
      Yu Qiu$^{1}$, Xudong Yan$^{1}$, Peixiang Luo$^{1}$, Jiapei Zhang$^{1}$,
      Ying Deng$^{1}$, Jie Zhou$^{1}$, Jinchao Zhang$^{1,\heartsuit}$\par}
    \vspace{10pt}
    {\fontsize{7.8pt}{10pt}\selectfont
      $^{1}$WeChat AI, Tencent \quad
      $^{2}$University of Chinese Academy of Sciences \par}
    \vspace{3pt}
    {\fontsize{7.4pt}{9pt}\selectfont
      $\clubsuit$ Core author. \quad $\dagger$ Tech Lead. \quad $\heartsuit$ Program Lead.\par}
  \end{center}%
}

\makeatletter
\AtBeginDocument{%
\renewcommand{\@maketitle}{%
  \vspace*{0.5pc}%
  \noindent\wechatteamauthor
  \vspace{6pt}%
  \noindent{\color{jcolour!35}\rule{\textwidth}{0.7pt}}\par
  \vspace{12pt}%
  \begin{center}
    {\color{jcolour}\@title\par}%
  \end{center}%
  \vspace{10pt}%
  \welaauthorblock
  \vspace{18pt}%
}%
}
\makeatother

\RenewEnviron{frontmatter}{\BODY}

\AddToShipoutPictureBG{%
  \AtPageCenter{%
    \makebox(0,0){%
      \rotatebox{35}{%
        {\fontsize{82pt}{96pt}\selectfont\TencentTitleFont\color{jcolour!12}Wechat AI}%
      }%
    }%
  }%
}

\papercat{Paper}

\runningauthor{Yuan et al.}

\jvolume{00}
\jnumber{0}
\jyear{2020}

\begin{document}

\begin{frontmatter}
\maketitle
\begin{abstract}
Long-term personal data offers rich opportunities for personalized assistance, yet trustworthy local analysis remains difficult: relevant evidence is scattered across heterogeneous sources and timelines, while on-device agents operate with bounded context and memory. 
Existing retrieval, memory, and context-management methods offer complementary mechanisms for grounding, storage, compression, and history access, yet jointly supporting record-level provenance, prior-evidence recovery, and cross-source coverage under on-device resource constraints remains underexplored.
To address this challenge, we propose \emph{WeLA}, an evidence-grounded on-device agent for personal world understanding. We formulate this challenge as a \emph{Verifiable Evidence Bottleneck}: under a bounded active context, the agent must expose sufficient evidence for current reasoning while preserving complete task evidence for later verification and recovery. 
WeLA addresses this bottleneck through complementary inference and learning mechanisms. 
At inference time, \emph{WeLA-H} implements an evidence runtime that sustains evidence-grounded reasoning under short-context budgets by registering observations in an addressable evidence ledger and using a built-in evidence-role classifier on the shared generation backbone to assign roles without generating tokens, informing evidence admission, activation, recycling, and recovery. 
During training, WeLA pairs \emph{WeLA-R}---an outcome-gated trajectory reward in which answer quality sets the ceiling and citation and retrieval quality determine the retained credit---with a separate classification loss for the evidence-role classifier, enabling the agent to learn to produce answers that are both correct and verifiably supported. 
To support WeLA's training and evaluation, we further construct \emph{WeTrace}, a synthetic personal-world dataset comprising 238 personal worlds, 657K life events, 785K records across five sources, and 38K closed-evidence tasks, 66\% of which require multiple sources. 
Under limited context budgets, WeLA-H achieves the highest Macro Evidence F1 among competing context-management harnesses; on the evaluated backbone models, WeLA delivers an average relative improvement of 26.8\% across six metrics spanning answer quality and evidence grounding, relative to the strongest baseline for each metric and backbone. 
\uline{The data and models will be available after internal approval.}
\end{abstract}


\vspace*{10pt}
{\noindent\color{jcolour!40}\rule{\linewidth}{2pt}}\par
\vspace*{12pt}
\end{frontmatter}

\section{Introduction}
\label{sec:introduction}

Personal agents increasingly face questions about a user's activities, relationships, routines, and behavioral changes over time. Answering them goes beyond preserving facts and past interactions in agent memory for later access: it requires constructing bounded conclusions from evidence distributed across conversations, payments, photos, social posts, and activity traces. Such evidence may span months and thousands of records, requiring entity and time resolution, aggregation, cross-source traversal, and reconciliation of supporting and conflicting observations. We refer to this capability as \emph{personal world understanding}. Because these records are sensitive, their analysis favors a user-authorized local environment, where agents operate with bounded context, memory, computation, and latency. Simply enlarging the context window does not resolve this tension. For models that cache keys and values for the full sequence, longer inputs increase memory use and decoding latency~\cite{xiao2024streamingllm}. Models may also fail to use evidence reliably depending on where it appears in the context~\cite{liu2024lost}. Truncation can remove details needed later, whereas free-form summarization can obscure record-level provenance, omit counter-evidence, or turn provisional interpretations into apparently established facts. Trustworthy local analysis therefore requires deciding what evidence the model should see now without losing what may need to be verified or recovered later.

Existing methods provide complementary components for longitudinal, multi-source personal analysis. Retrieval-augmented generation~\cite{lewis2020rag} and ReAct-style tool use~\cite{yao2023react} improve access to external information. MemGPT manages information across memory tiers~\cite{packer2023memgpt}, and A-MEM organizes memories as evolving linked notes~\cite{xu2025amem}. Recent context-management methods compress accumulated trajectories~\cite{kang2025acon}, evolve reusable context~\cite{zhang2025ace}, or expose interaction history through a programmatic environment~\cite{lin2026context}. These approaches improve information access, retention, and compression, yet evidence-grounded personal understanding across extended time spans and heterogeneous sources under on-device resource constraints remains underexplored. The central question is how a local agent can reason over such records without placing the full history in context or losing evidence that later reasoning steps may need.

We formulate this problem as the \emph{Verifiable Evidence Bottleneck}. Given a query, a collection of long-term personal records, and a bounded active-context budget, an agent must maintain a compact evidence view sufficient for the current reasoning step while preserving complete task evidence for later verification and recovery. This formulation separates the evidence accumulated throughout a task from the subset currently exposed to the model. Based on this formulation, we introduce \emph{WeLA}, an evidence-grounded on-device agent for personal world understanding. Following the principle of \emph{Everything as Evidence}, WeLA registers retrieved records, aggregate statistics, derived results, tool failures, and provisional claims in an addressable evidence ledger, and dynamically activates the evidence needed at each reasoning step.

WeLA addresses the bottleneck through complementary inference and learning mechanisms. At inference time, \emph{WeLA-H} implements an evidence runtime that registers observations in an addressable, provenance-preserving ledger, uses a built-in, non-autoregressive evidence-role classifier on the shared generation backbone to assign evidential roles to eligible entries, and constructs a bounded active view through budget-aware activation, recycling, and recovery. When the active view reaches its context budget, entries are recycled from the view while remaining searchable and expandable in the ledger, allowing subsequent reasoning steps to recover prior evidence by stable address.
At training time, \emph{WeLA-R} provides an outcome-gated trajectory reward for learning answers that are both correct and verifiably supported. It sets answer quality as the credit ceiling and uses citation and retrieval quality to determine how much credit is retained, distinguishing evidence-grounded trajectories from those that rely on incomplete retrieval or guessed citations. Evidence admission is supervised separately through a classification loss; generation and the evidence-role classifier share backbone representations while retaining distinct trajectory-level and candidate-level learning objectives.

Training and evaluating such an agent requires longitudinal, multi-source personal worlds with record-level evidence annotations. We therefore construct \emph{WeTrace}, a fully synthetic benchmark calibrated only with anonymized aggregate statistics from volunteer data. Each personal world combines a persona, social graph, routines, and event timeline with partial observations across five sources: chat, payment, activity, album, and moment. Each task is supported by a closed evidence subgraph. The resulting benchmark contains 238 synthetic personal worlds, 657K life events, 785K records, and 38K tasks; 66\% of the tasks require multiple sources.

We evaluate WeLA at both the runtime and overall agent levels. Under matched context budgets, WeLA-H achieves the highest Macro Evidence F1 at every tested budget; at a 2k-token budget, it achieves an 8.1\% relative improvement over the strongest baseline, demonstrating stronger evidence management under constrained contexts. Across multiple backbone models and metrics covering answer quality, evidence grounding, and source-level retrieval and selection, WeLA achieves an average relative improvement of 26.8\% over the previous best result for each metric. Together, these results demonstrate that WeLA delivers both more effective evidence management under constrained contexts and stronger overall agent performance.

Our contributions are as follows:
\begin{itemize}
    \item We formulate on-device personal world understanding as the \emph{Verifiable Evidence Bottleneck}, separating complete, recoverable task evidence from the bounded evidence view available to the model at each reasoning step.
    \item We develop \emph{WeLA-H}, an evidence runtime that preserves addressable provenance and constructs bounded active views through admission informed by the evidence-role classifier, followed by activation, recycling, and recovery.
    \item We develop \emph{WeLA-R}, an outcome-gated trajectory reward that aligns answer quality with observable retrieval and citation, together with a separate classification loss for the evidence-role classifier.
    \item We construct \emph{WeTrace}, a fully synthetic benchmark with 238 coherent personal worlds and 38K tasks grounded in closed evidence graphs, designed to evaluate answer quality, evidence grounding, and cross-source evidence acquisition.
\end{itemize}

The remainder of this paper is organized as follows. Section~\ref{sec:wetrace} presents the construction and validation of WeTrace. Section~\ref{sec:method} introduces WeLA and details its evidence bottleneck, runtime, and learning objectives. Section~\ref{sec:experiments} reports the evaluation setup and experimental results. Section~\ref{sec:positioning} positions WeLA against related approaches, Section~\ref{sec:limitations} discusses limitations and future directions, and Section~\ref{sec:conclusion} concludes the paper.

\section{WeTrace: An Evidence-Grounded Benchmark for Personal World Understanding}
\label{sec:wetrace}

WeTrace is designed to evaluate evidence-grounded personal world understanding. Calibrated by anonymized aggregate priors, it constructs coherent personal worlds that connect personas, social graphs, routines, and event timelines with partial observations across multiple sources. Each task is supported by a closed evidence subgraph, enabling evaluation of entity and temporal resolution, intermediate computation, cross-source traversal, provenance preservation, and boundary-aware conclusions. This section first defines the benchmark scope, then describes the aggregate priors, personal-world synthesis, closed-evidence task construction, and validation of distributional realism and evidence complexity.

\subsection{Scope of Personal Understanding over Connected Traces}
\label{sec:scope}

WeChat is not only a communication channel: it connects people, content, services, payments, groups, and everyday activities. We therefore treat WeChat-like data as connected, longitudinal traces rather than isolated records. The benchmark focuses on evidence-grounded understanding of observable activities, relationships, routines, and behavioral changes.

An individual record is usually narrow, but its meaning changes when linked to other records through shared people, events, topics, locations, and time. A message may express a plan, a payment may confirm an action, and a moment post or activity trace may reveal how that event was experienced. These links turn partial observations into traces of a coherent personal world. Many personal questions therefore require more than retrieving relevant messages. Explaining a relationship change, a disrupted routine, or a period of increased pressure may require connecting weak signals across communication, payments, groups, moments, and activity. WeTrace organizes records around these connections so that tasks evaluate evidence composition rather than single-source relevance. 

\begin{figure*}[!h]
\centering
\includegraphics[width=0.75\textwidth]{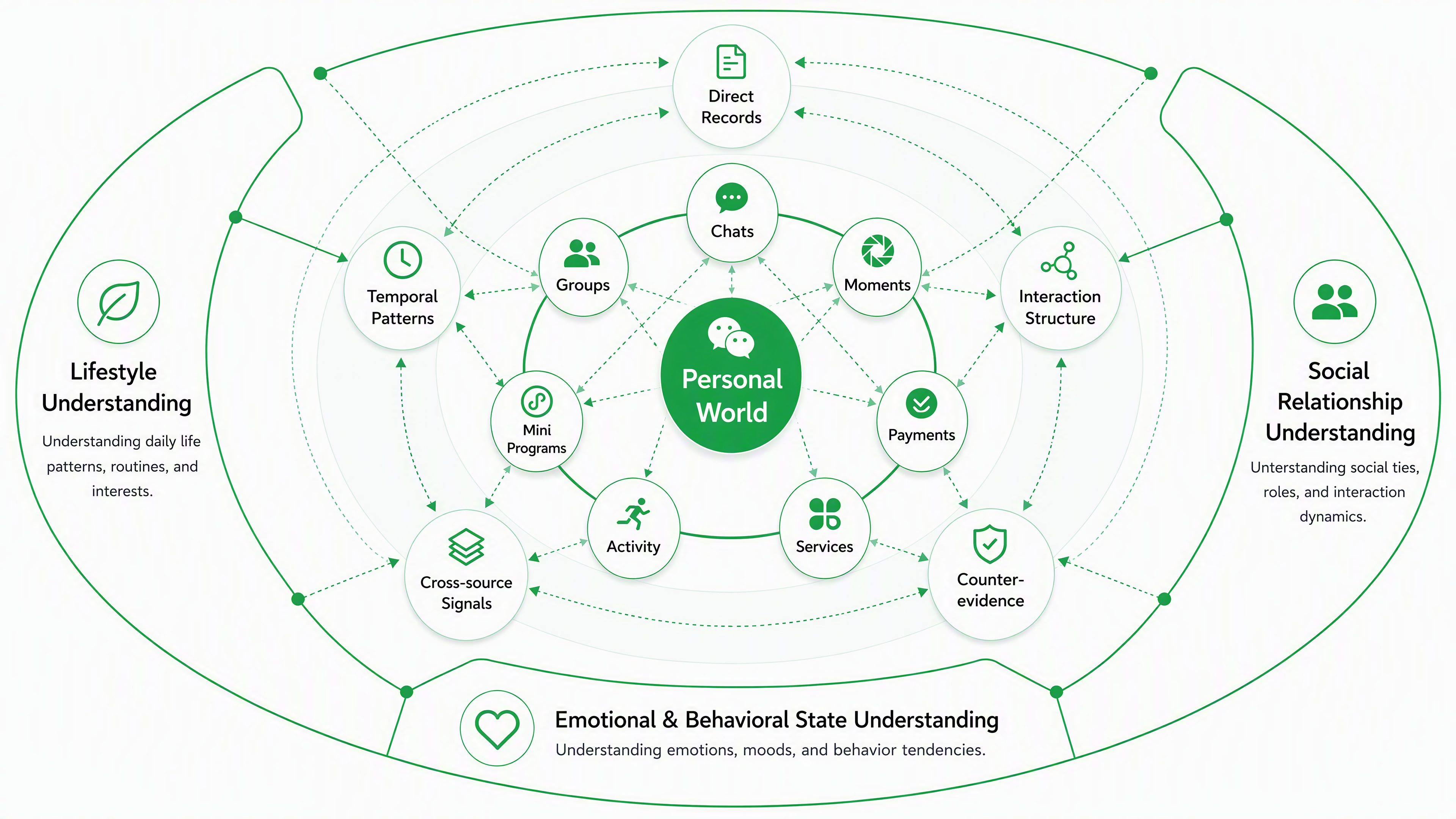}
\caption{Scope of personal understanding over WeChat data. WeChat data forms connected life traces around a personal world. These traces provide multiple evidence forms, including direct records, temporal patterns, interaction structures, cross-source signals, and counter-evidence, which together support lifestyle, social relationship, and emotional or behavioral state understanding under evidence-grounded boundaries.}
\label{fig:scope_overview}
\end{figure*}

Collectively, these connected traces reveal three aspects of a user's personal world: what the user does, whom the user interacts with, and how observable behavior changes over time. Accordingly, the benchmark organizes its task scope around lifestyle, social relationships, and emotional or behavioral state.
Lifestyle understanding concerns routines and habits reflected in payments, service usage, mobility, activity, posting, and communication rhythms. Social relationship understanding combines private chats with group co-presence, transfers, red packets, shared events, and moment interactions to characterize social roles and relationship changes. Emotional or behavioral state understanding focuses on observable signals---such as late-night activity, response latency, exercise, spending, and expression frequency---without inferring hidden mental states or making clinical claims. Figure~\ref{fig:scope_overview} summarizes how multi-source observations and evidence forms around a personal world support these three dimensions of understanding.

\begin{table*}[!h]
\caption{Three dimensions of personal understanding over WeChat data, with their guiding questions, representative evidence, and example tasks.}
\label{tab:understanding_dimensions}
\begin{tabularx}{\linewidth}{l L L L}
\specialrule{\heavyrulewidth}{0pt}{0pt}
\rowcolor{jcolour!15}Dimension & Core question & Typical WeChat evidence & Example understanding task\\
\specialrule{\lightrulewidth}{0pt}{0pt}
Lifestyle understanding & How does the user live? & Payments, service usage, activity traces, posting rhythm, time-of-day messaging & Identify changes in daily routine, spending rhythm, mobility, or work--life patterns\\
\rowcolor{gray!8} Social relationship understanding & What is the relation between the user and others? & Private chats, group co-presence, red packets, transfers, mentions, moment interactions & Determine relationship strength, social role, relationship change, or low-frequency high-trust ties\\
Emotional and behavioral state understanding & What behavioral state is the user in? & Language tone, response latency, late-night activity, spending anomalies, exercise changes, expression frequency & Explain observable stress, busyness, disruption, recovery, or other behavioral signals\\
\bottomrule
\end{tabularx}
\end{table*}

\subsection{Aggregate Priors from Private WeChat Traces}
\label{subsec:private_wechat_priors}

Constructing WeTrace involves two distinct requirements. First, the records within each synthetic personal world must form coherent longitudinal traces: conversations, activities, and social ties should remain consistent across sources and over time, rather than being sampled as independent records. Second, the statistical properties of the resulting worlds should reflect plausible WeChat usage patterns rather than arbitrary design assumptions. To calibrate these properties, we use \textcolor{jcolour}{anonymized aggregate statistics} from volunteer-provided WeChat data as distributional priors, not as cross-record traces or content templates.

Our empirical analysis uses aggregated statistics from \textcolor{jcolour}{volunteer-provided WeChat personal data} to calibrate the conversational, temporal, and social-interaction components of WeTrace. We collected approximately 23K reconstructed interaction sessions and 418K messages, spanning observation windows of 102 to 1,156 days, active-day ranges of 101 to 907 days, and 124 to 641 contacts per user. No raw messages, contact identities, original timestamps tied to real users, or personally identifiable records are included in the released benchmark.

From these aggregate statistics, we estimate three groups of priors for realistic personal-world synthesis. Temporal priors describe hourly activity patterns, weekday--weekend differences, burstiness, and long-term variation. Social priors characterize long-tailed contact interactions, core-contact concentration, and the stability of contact rankings over time. Conversation-structure priors cover session length and duration, turn-taking, response latency, message-type composition, and short-message dominance. These priors calibrate only the statistical properties of generation. They neither determine individual released records nor provide templates derived from real personal content.

In this way, private WeChat data plays an essential role in WeTrace. It is not treated as a source of publishable examples, but as a source of aggregate constraints for building synthetic personal worlds. This design avoids releasing original personal content while preventing the benchmark from becoming purely imagined data: all released users, contacts, events, records, and tasks are newly generated, but their statistical regularities are calibrated using aggregate statistics from WeChat volunteers.

\subsection{From Aggregate Priors to Coherent Personal Worlds}
\label{subsec:coherent_personal_worlds}

WeTrace uses the aggregate priors to construct coherent synthetic personal worlds. Each world represents a synthetic WeChat user with a stable identity, routine, social environment, and long-term life trajectory. This design avoids treating synthetic data as a collection of independent records. The goal is not only to make each record individually plausible, but also to make the records jointly consistent as traces of the same person over time.

WeTrace constructs each personal world in several stages. It first samples a persona that specifies broad user attributes such as life stage, occupation type, city context, communication style, and consumption level. It then builds a routine profile that defines recurring patterns, including weekday and weekend rhythms, active hours, spending habits, posting frequency, and activity tendencies. Around this user, WeTrace constructs a social graph containing family members, close friends, colleagues, groups, and weak ties. These entities are assigned persistent roles and interaction strengths so that relationships remain recognizable across time and across data sources.

On top of this latent world, WeTrace generates a long-term event timeline. Events include routine activities, social gatherings, work-related periods, travel, shopping, exercise, festivals, relationship changes, and temporary disruptions. Each event is anchored by participants, time windows, locations, topics, and potential effects on the user's observable behavior. The event timeline provides the semantic and temporal backbone of the synthetic world: later records are generated as observations of these events rather than as isolated samples.

Finally, WeTrace derives source-specific WeChat records from the event timeline. A single event may leave traces in multiple sources, such as chat messages for planning, payment records for transactions, album photos for visual memory, moment posts for public expression, and activity traces for behavioral signals. At the same time, WeTrace does not assume that every event is fully observed. An observation model determines which sources appear according to event type, user habit, relationship strength, and time. This preserves the incompleteness of real personal data: important events may be supported by partial evidence, weak signals, or even missing records.

Once generation is complete, the multi-source records are fixed as a personal corpus from which all downstream evaluation tasks are constructed. By separating personal-world synthesis from task construction, WeTrace evaluates evidence-grounded understanding over pre-existing personal traces rather than question-conditioned data.

\subsection{Agentic Tasks with Closed Evidence}
\label{subsec:agentic_tasks_closed_evidence}

WeTrace constructs each task in two stages: it first organizes a frozen personal corpus as a personal evidence graph, and then derives a query and its supporting evidence from that graph. The graph has two layers. The latent layer contains the user, contacts, groups, events, locations, topics, time windows, and behavioral states, while the observable layer contains source-specific records such as chats, payments, moments, albums, and activity traces. Edges connect people to events, events to times and locations, records to mentioned entities or topics, and records to the claims they support or weaken. This structure preserves the cross-record relationships that a flat collection would obscure.

For each query, WeTrace identifies a minimal evidence subgraph sufficient to support the answer. This subgraph specifies the entities to resolve, time windows to compare, sources to inspect, quantities to compute, and records that support or constrain the conclusion. A task satisfies the closed-evidence criterion only when this entire subgraph is contained in the frozen personal corpus. Task inclusion therefore depends on whether the required evidence is available, not merely on whether the question sounds natural; even a short query may require a complex evidence program.

The dependencies within this subgraph determine the task's agentic complexity. Each reasoning hop resolves a variable needed for a later step, such as a person, event, time window, source, behavioral state, or aggregate statistic. For example, to answer ``Who did I interact with most frequently in the past six months, and what non-chat activities did we share?'', the agent must first rank contacts from interaction records and identify the relevant person. It can then retrieve albums, payments, moments, or other records involving that person. Temporal-change, event-centered, and cross-source validation tasks follow similar conditional evidence paths. Task difficulty therefore arises from the dependency structure of evidence acquisition rather than from query length or wording.

The natural query, gold answer, and evidence annotations are all derived from the same closed evidence subgraph. Quantitative components such as counts, sums, rankings, comparisons, time filters, and trends are computed from graph-linked records. Interpretive components remain restricted to the subgraph and tied to supporting record identifiers. The user-facing query hides intermediate variables and record-level answers, while each released task retains the gold answer, supporting evidence identifiers, expected sources, hop count, hop types, and evidence dependency chain. This design enables WeTrace to evaluate both answer correctness and recovery of the intended evidence path.

\subsection{Distributional Consistency and Evidence Complexity}
\label{subsec:distributional_consistency_evidence_complexity}

After constructing WeTrace, we evaluate whether it provides a credible and sufficiently challenging test bench for personal agents. This requires two complementary forms of validation: corpus-level \emph{realism} and task-level \emph{complexity}. Realism assesses whether the synthetic personal worlds reproduce key statistical characteristics of WeChat-like digital lives, including population diversity, longitudinal rhythms, source-level record composition, and alignment with private WeChat-derived aggregate priors. Complexity assesses whether the benchmark tasks require evidence composition rather than direct lookup or open-ended generation, with dependencies involving temporal aggregation, cross-source comparison, adaptive drill-down, and provenance-preserving support. Together, these two dimensions establish whether WeTrace is both behaviorally plausible as a synthetic digital-life corpus and sufficiently demanding as a benchmark for local personal agents.

\begin{figure*}[!t]
\centering
\includegraphics[width=\textwidth]{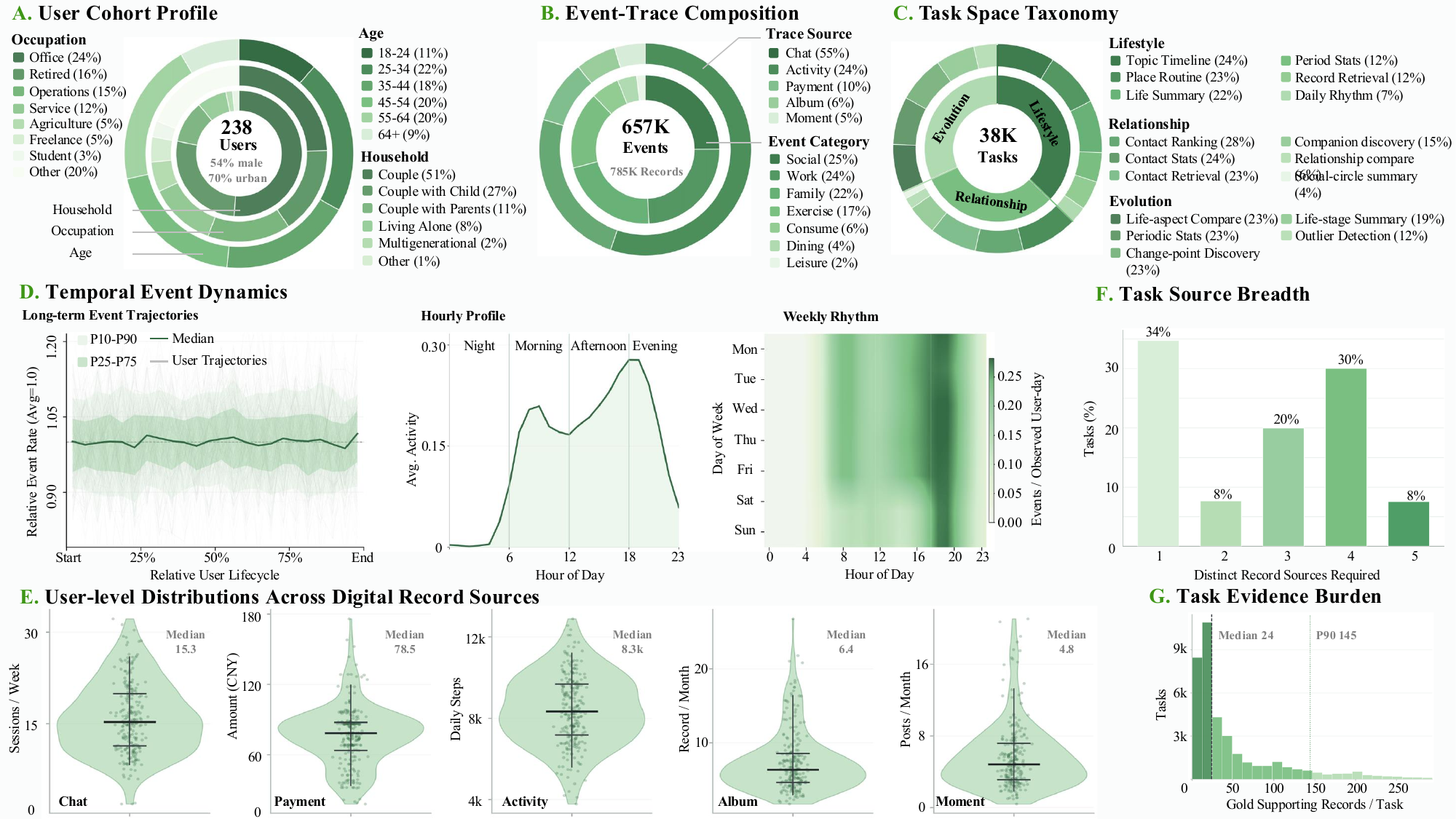}
\caption{Distributional profile of WeTrace data and tasks. The panels summarize user cohort composition, event-trace composition, task-space taxonomy, temporal event dynamics, user-level distributions across digital record sources, task-source breadth, and task evidence burden.}
\label{fig:wetrace_data_profile}
\end{figure*}

Figure~\ref{fig:wetrace_data_profile} summarizes the corpus-level realism of WeTrace from four complementary views:
\begin{itemize}
    \item \textcolor{jcolour}{User cohort profile.} Panel A shows that WeTrace covers 238 synthetic users with broad demographic and lifestyle variation. The cohort is balanced across gender (54\% male), includes both urban and rural users (70\% urban), and spans age groups from 18--24 to 65+. The occupation and household rings further show heterogeneous life contexts, including office workers, retired users, operations and service workers, agricultural or freelance users, students, couples, families with children, users living with parents, and users living alone.
    \item \textcolor{jcolour}{Event--trace composition.} Panel B shows that these users are grounded in 657K life events and 785K observable digital records. The event layer covers social, work, family, exercise, consumption, dining, and leisure activities, while the trace layer spans chat, activity, payment, album, and moment records. This confirms that WeTrace is organized around latent life events and their partial multi-source observations, rather than around independently sampled documents.
    \item \textcolor{jcolour}{Temporal event dynamics.} Panel D examines whether the synthetic worlds exhibit longitudinal and periodic structure. The long-term trajectories remain close to each user's average event rate while preserving individual variation, and the hourly and weekly rhythm plots reveal structured daily activity patterns instead of uniform random sampling.
    \item \textcolor{jcolour}{User-level source distributions.} Panel E reports per-user distributions across the five digital record sources. Median values include 15.3 chat sessions per week, 78.5 CNY per payment, 8.3K daily steps, 6.4 album records per month, and 4.8 moment posts per month. These source-level distributions indicate that WeTrace preserves heterogeneous behavioral traces across communication, transaction, activity, visual memory, and self-expression channels.
\end{itemize}
Together, these panels show that the synthetic benchmark has the statistical shape of long-term WeChat-like digital lives: diverse users, multi-category events, heterogeneous source traces, and temporally structured behavior.

\begin{wrapfigure}[25]{r}{0.42\linewidth}
  \centering
  \includegraphics[width=\linewidth]{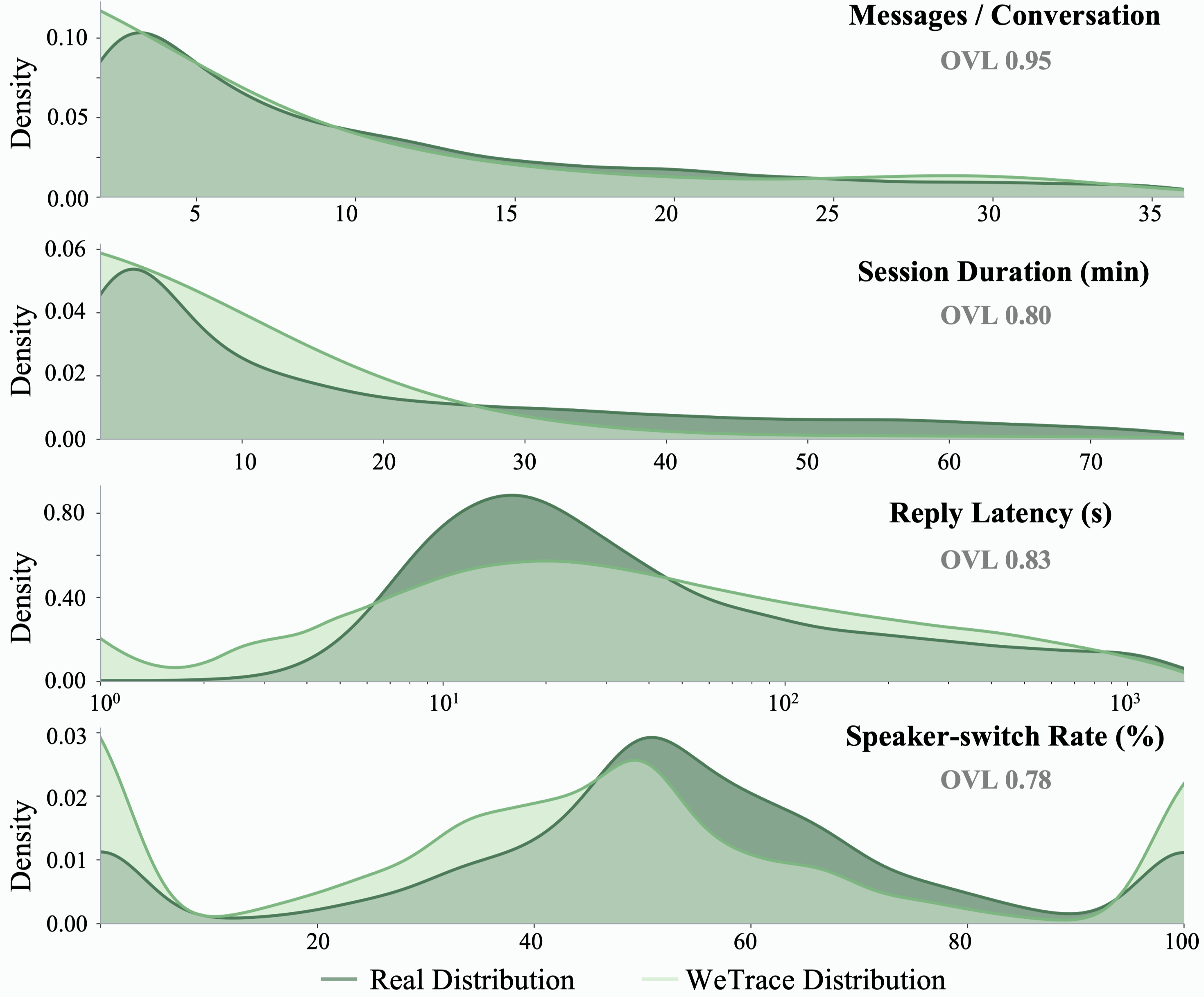}
  \caption{Real--synthetic conversational alignment across messages per conversation, session duration, reply latency, and speaker-switch rate. Curves compare anonymized aggregate volunteer statistics with WeTrace records; each panel reports the overlap coefficient (OVL), where higher values indicate closer marginal-distribution alignment.}
  \label{fig:real_synthetic_distribution}
  \vspace{-4pt}
\end{wrapfigure}
We further evaluate the realism of WeTrace by comparing its conversational statistics with aggregate patterns derived from volunteer-provided real WeChat data. The calibration data contains approximately 420K real behavioral observations after anonymized aggregation. Figure~\ref{fig:real_synthetic_distribution} reports this comparison using four conversational indicators: messages per conversation, session duration, reply latency, and speaker-switch rate. We measure distributional alignment with the overlap coefficient~\cite{inman1989overlap},
\[
\mathrm{OVL}(p,q)=\int \min(p(x),q(x))\,dx,
\]
where \(p\) and \(q\) denote the real and synthetic density estimates. OVL ranges from 0 to 1: 1 means the two marginal distributions are identical, while 0 means they do not overlap. In this benchmark, OVL is used as a shape-alignment diagnostic rather than a privacy or memorization measure. For this analysis, we interpret values above 0.70 as acceptable alignment and values around or above 0.80 as strong alignment. As shown in Figure~\ref{fig:real_synthetic_distribution}, WeTrace achieves strong alignment on messages per conversation (0.95), session duration (0.80), and reply latency (0.83), and acceptable-to-strong alignment on speaker-switch rate (0.78). These results indicate that WeTrace preserves major conversational regularities of real WeChat usage while keeping all released records fully synthetic.

Figure~\ref{fig:wetrace_data_profile} also characterizes the task-level complexity of WeTrace. These task statistics show that WeTrace evaluates evidence acquisition and evidence organization, not merely answer generation. Its complexity comes from structured evidence dependencies across sources, time periods, entities, and derived intermediate variables:
\finishwrapfigure
\begin{itemize}
    \item \textcolor{jcolour}{Task-space taxonomy.} Panel C shows that the 38K released tasks are distributed across three major personal-understanding scenes: lifestyle, relationship, and longitudinal change. Each scene contains multiple task forms rather than a single query template. Lifestyle tasks cover topic timelines, place routines, life summaries, period statistics, record retrieval, and daily-rhythm comparison. Relationship tasks cover contact ranking, contact statistics, contact retrieval, companion discovery, relationship comparison, and social-circle summary. Longitudinal-change tasks cover life-aspect comparison, change-point discovery, periodic statistics, life-stage summary, and outlier detection. This taxonomy ensures that WeTrace evaluates diverse personal reasoning behaviors instead of a narrow lookup task family.
    \item \textcolor{jcolour}{Source breadth.} Panel F reports how many distinct record sources are required by each task. Only 34\% of tasks are single-source, while the remaining tasks require evidence from multiple sources; in particular, 30\% require four sources and 8\% require all five sources. This shows that a large portion of WeTrace tasks cannot be solved by retrieving from one isolated table or document collection, but require agents to combine heterogeneous traces such as chats, payments, activities, albums, and moments.
    \item \textcolor{jcolour}{Evidence burden.} Panel G measures the number of gold supporting records per task. The median task requires 24 supporting records, and the 90th percentile reaches 145 records. This indicates that task difficulty is not only semantic but also evidential: agents must identify, aggregate, filter, and preserve provenance for a non-trivial set of records before producing an answer.
\end{itemize}

We release WeTrace as user-level splits for training, validation, and testing. The split is performed at the synthetic-user level with an 80/10/10 ratio, rather than by randomly partitioning tasks. This avoids leakage across splits: tasks from the same user share the same persona, social graph, event timeline, and record collection, so placing different tasks from one user into different splits would allow models to implicitly reuse user-specific context.

The released task format follows the same closed-evidence principle used in task construction. Each instance separates the user-facing query from the hidden evaluation contract: the model receives a natural prompt, while the benchmark retains structured fields describing the intended time scope, task type, required evidence views, supporting records, gold answer, and agenticity attributes. This design makes the benchmark usable both as an instruction-following dataset and as an evidence-grounded evaluation suite. It also allows analyses beyond final-answer accuracy, such as whether an agent retrieved the right sources, covered the required evidence views, respected the query time, and followed adaptive dependencies when later evidence depends on an intermediate result.

The above design makes WeTrace a benchmark for executing evidence programs over personal data, rather than for answering isolated natural-language questions. A user query is short on the surface, but its gold solution may specify a sequence of operations: resolve the time scope, choose the relevant sources, aggregate records within each interval, identify a derived entity or period, and then condition later evidence acquisition on that intermediate result. 
This structure is precisely what makes local personal understanding difficult. The agent must keep track of what has been computed, which evidence supports each intermediate conclusion, which sources remain to be checked, and how provenance should be preserved under a limited context budget. WeTrace therefore motivates the method introduced next: WeLA, an evidence-based local agent that represents context not as accumulated retrieval output, but as an evolving evidence state.

\section{WeLA: An Evidence-Based Agent for Local Personal Understanding}
\label{sec:method}

WeLA is an evidence-based local agent for personal understanding. It is motivated by a central tension: local agents must keep their active context compact under bounded memory, computation, latency, and context capacity, yet reliable personal understanding requires traceable, cross-source, and sometimes counter-evidence. WeLA addresses this tension through the principle of \emph{Everything as Evidence}, which treats context not as a buffer of retrieved records, but as a compact evidence state for the current query.

This section develops WeLA in three parts. First, we define the \emph{Verifiable Evidence Bottleneck}: when the evidence needed to answer and verify a query exceeds the active-context budget, the agent must maintain a compact, sufficient, and record-level verifiable evidence view while keeping evidence outside that view recoverable. Second, we introduce \emph{WeLA-H}, which addresses this bottleneck through two coupled mechanisms. Rather than appending each new observation to a growing transcript, it iteratively updates a role-aware evidence state after every action and observation; in parallel, an addressable evidence ledger preserves complete artifacts and provenance so that evidence removed from the active view can later be searched, expanded, and reactivated. Within this process, the evidence-role classifier governs evidence admission during state transitions. Third, we introduce \emph{WeLA-R}, the learning design for evidence-grounded generation. It uses an outcome-gated trajectory reward in which answer quality sets the credit ceiling and citation and retrieval quality determine the retained credit; within the same design, the evidence-role classifier is trained directly with a classification loss rather than through the terminal trajectory reward.

\begin{figure*}[!h]
\centering
\includegraphics[width=\textwidth]{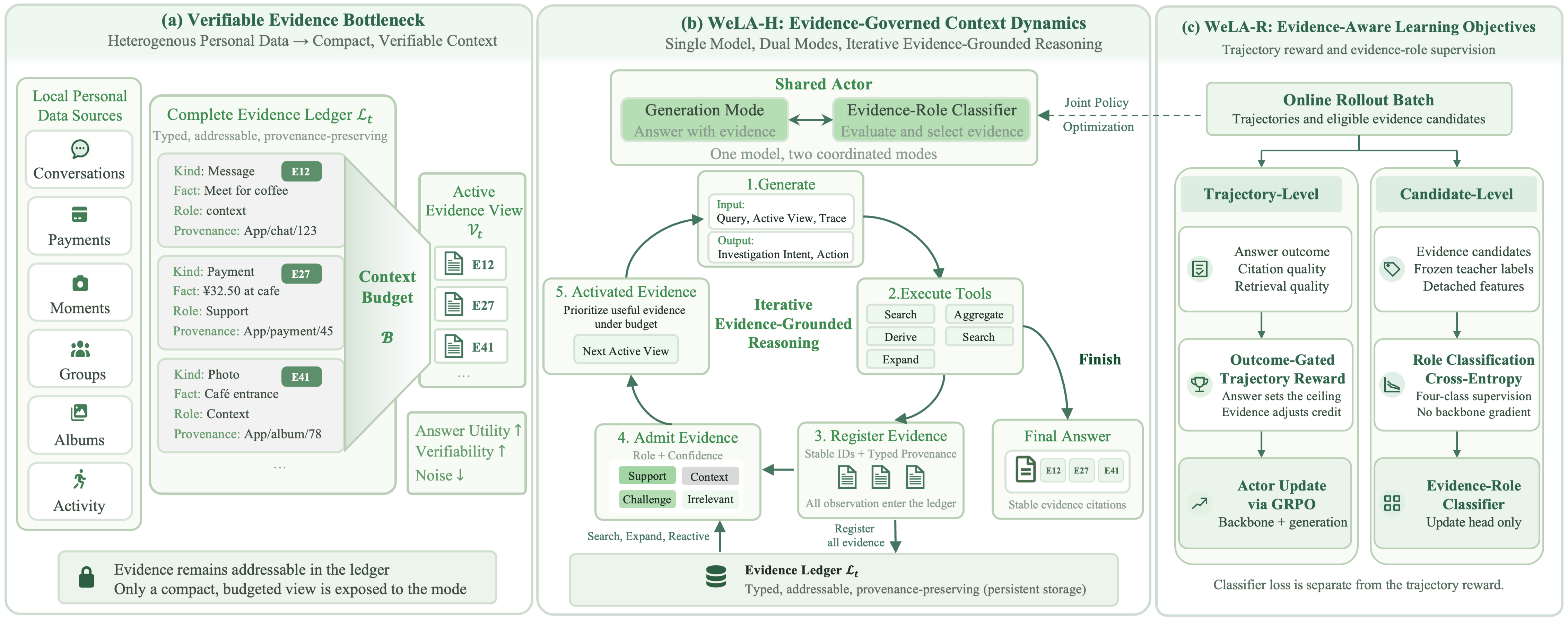}
\caption{Overview of the evidence-centered WeLA framework. (a) A complete, addressable evidence ledger is separated from the compact active view exposed under the context budget. (b) WeLA-H iteratively generates actions, executes tools, registers observations, assigns evidence roles, and activates the next budgeted view. (c) From the same online rollout batch, GRPO updates the Actor using an outcome-gated trajectory reward based on answer, citation, and retrieval quality, while a separate cross-entropy loss on teacher-labeled evidence candidates updates only the evidence-role classifier head. Sections~\ref{subsec:evidence_governed_context_dynamics} and~\ref{subsec:wela_reward} specify the current formulation.}
\label{fig:wela_method_architecture}
\end{figure*}

\subsection{Verifiable Evidence Bottleneck}
\label{subsec:verifiable_evidence_bottleneck}

Local personal understanding creates a capacity mismatch between the evidence needed to answer and verify a query and the evidence that a local model can inspect within a bounded active context. We call this the \emph{Verifiable Evidence Bottleneck}. Addressing it requires a compact evidence view that is sufficient for the current reasoning step and verifiable at the record level, while evidence outside that view remains available for later recovery.

Given a query \(q\), a long-term personal record collection \(R\), and an active-context budget \(B\), let \(\mathcal{L}_t\) denote the complete, recoverable evidence accumulated by step \(t\), and let \(H_t\) denote the recent interaction trace. The desired active view is characterized by
\[
V_t^*
\in
\arg\max_{V\subseteq\mathcal{L}_t}
\left[
\mathrm{AnswerUtility}(V,q)
+
\lambda_v\mathrm{Verifiability}(V)
-
\lambda_n\mathrm{Noise}(V,q)
\right],
\]
subject to
\[
\mathrm{ActiveCost}(q,V,H_t)\le B.
\]
Here, \(\mathrm{AnswerUtility}\) measures how well the view supports the current reasoning objective, \(\mathrm{Verifiability}\) favors evidence with recoverable record-level provenance, and \(\mathrm{Noise}\) penalizes content that consumes context without contributing to the investigation.

Balancing these terms requires separating the complete evidence state \(\mathcal{L}_t\) from the bounded active view \(V_t\). An entry may leave \(V_t\) to reduce current context cost, but it must remain in \(\mathcal{L}_t\) with its provenance intact. The bottleneck is therefore not merely a retrieval or compression problem: the agent must continually expose the evidence needed now while keeping previously accumulated evidence verifiable and recoverable.

This distinction also clarifies the principle of \emph{Everything as Evidence}. It does not treat every artifact as a verified fact or require every artifact to remain in the prompt. Instead, any artifact that may affect investigation, verification, uncertainty, or subsequent action remains explicitly represented in the complete evidence state, while only a compact, role-aware subset is activated for reasoning. The following section describes how WeLA-H implements this separation over a multi-step trajectory.

\subsection{WeLA-H: Evidence-Governed Context Dynamics}
\label{subsec:evidence_governed_context_dynamics}

We operationalize the preceding formulation through \emph{WeLA-H}, which combines two mechanisms: an iteratively updated evidence state instead of an ever-growing transcript, and an addressable ledger that preserves complete artifacts and provenance outside the active context. Each step follows a single state-transition loop: generate an action, execute it, register the resulting observations, assign roles with the evidence-role classifier, and activate the next budgeted view.

At step \(t\), the state is
\[
S_t=\langle q,\mathcal{L}_t,V_t,H_t\rangle,
\]
where \(\mathcal{L}_t\) is the complete evidence ledger, \(V_t\subseteq\mathcal{L}_t\) is the active evidence view, and \(H_t\) is the recent interaction trace. Given the available sources and tools \(\Sigma_R\), the generation mode infers the immediate investigation intent \(I_t\) and action \(a_t\), after which execution returns observations \(O_t\):
\[
\begin{aligned}
(I_t,a_t)&=\pi_{\theta}(q,V_t,H_t,\Sigma_R),\\
O_t&=\operatorname{Exec}(a_t;R,\mathcal{L}_t).
\end{aligned}
\]
Actions may retrieve records, compute aggregates, derive results, inspect the ledger, or produce the final answer. Because each new observation can reveal entities, dates, or source dependencies needed by the next action, planning and acquisition remain interleaved.

Before an observation can leave the active context, WeLA-H registers it in the ledger:
\[
\widehat{\mathcal{L}}_{t+1}
=
\mathcal{R}(\mathcal{L}_t,O_t,a_t).
\]
Each registered entry is a typed, provenance-preserving unit,
\[
e_i
=
\big\langle
\underbrace{\mathit{id}_i}_{\mathrm{address}},
\underbrace{\kappa_i}_{\mathrm{kind}},
\underbrace{x_i}_{\mathrm{raw\ payload}},
\underbrace{f_i}_{\mathrm{compact\ fact}},
\underbrace{\rho_i}_{\mathrm{role}},
\underbrace{c_i}_{\mathrm{confidence}},
\underbrace{\pi_i}_{\mathrm{provenance}}
\big\rangle .
\]
Here, \(\kappa_i\) distinguishes raw records, aggregates, derived evidence, tool errors, and model claims; \(x_i\) preserves the original artifact, \(f_i\) provides its compact representation, and \(\pi_i\) links it to source records or parent evidence. Registration assigns stable addresses before filtering: aggregates retain their basis records, derived results retain parent links, failures constrain subsequent actions, and provisional claims require external support before serving as answer evidence.

The evidence-role classifier then assigns a role to each eligible newly registered entry:
\[
\mathcal{L}_{t+1}
=
\mathcal{G}^{\mathrm{role}}_{\theta,\phi}
(\widehat{\mathcal{L}}_{t+1};q,I_t).
\]
For candidate input \(z_i\), which contains only information visible at decision time, the shared backbone and classification head compute
\[
\begin{aligned}
p_{\theta,\phi}(\rho\mid z_i)
&=\operatorname{softmax}\!\left(W_{\phi}h_{\theta}(z_i)+b_{\phi}\right)_{\rho},\\
\widehat{\rho}_i
&=\arg\max_{\rho\in\mathcal{Y}}p_{\theta,\phi}(\rho\mid z_i),\\
\mathcal{Y}
&=\{\mathrm{support},\mathrm{challenge},\mathrm{contextual},\mathrm{irrelevant}\}.
\end{aligned}
\]
The predicted role and confidence are written back to the ledger. Supporting and challenging entries form the derived set \(K_{t+1}=\operatorname{Accept}(\mathcal{L}_{t+1})\) of direct answer evidence; contextual entries may guide later acquisition, while irrelevant entries remain addressable without activation priority. Aggregates over traceable basis records may follow type-specific admission policies, and derived results remain linked to their parents.

Finally, WeLA-H updates the recent trace and constructs the next active view:
\[
\begin{aligned}
H_{t+1}&=\operatorname{Update}(H_t,a_t,O_t),\\
V_{t+1}&=\mathcal{V}_{B}(q,\mathcal{L}_{t+1},K_{t+1},H_{t+1}),
\end{aligned}
\]
subject to
\[
\mathrm{ActiveCost}(q,V_{t+1},H_{t+1})\leq B.
\]
Activation prioritizes supporting and challenging evidence, followed by contextual and newly observed entries relevant to the next action. When the budget is exceeded, earlier interactions or evidence cards leave the active view but remain in the ledger, where they can later be searched, expanded, and reactivated. This separation also supports cross-source qualification: reduced chat frequency may support a change in interaction pattern, while continued payments or group co-participation may challenge a stronger conclusion of relationship decay. Failed acquisition is retained as a tool outcome rather than treated as evidence of absence.

Inference ends when the model answers, further acquisition is unlikely to help, or the reasoning budget is exhausted. The final answer cites stable ledger identifiers,
\[
F_T=\operatorname{Cite}(q,V_T,\mathcal{L}_T),
\]
which expose record-level, basis-record, or parent-evidence provenance. The ledger is scoped to the current query and released after answering rather than retained as cross-query personal memory.

\subsection{WeLA-R: Evidence-Aware Learning Objectives}
\label{subsec:wela_reward}

Prior work has used fine-grained rewards to improve answer correctness and citation support~\cite{huang2024citationrewards}. Ground-GRPO scores citations for statements that contain an exact answer match, using documents supplied to the model~\cite{sim2025groundgrpo}. WeLA-R evaluates both the citations in the final answer and the records shown to the model over the course of its own investigation. It pairs this trajectory reward for Actor optimization with a separate classification objective that supervises the role of each eligible evidence entry. The two objectives reuse each online rollout batch but follow separate gradient paths and are updated sequentially within the batch.

\par\smallskip
\noindent\textcolor{jcolour}{\textbf{(1) Trajectory-level objective: Total reward.}}\par\nobreak\smallskip

\textcolor{jcolour}{\textbf{Answer outcome.}} A valid trajectory \(\tau\) terminates with answer text and ledger citations; invalid outputs, budget exhaustion, or failure to answer receive zero reward. For a valid trajectory, deterministic answer fields are normalized and compared with the reference to obtain \(S(\tau)\in[0,1]\), while a holistic evaluator scores the complete response as incorrect, partially correct, or fully correct, giving \(J(\tau)\in\{0,0.5,1\}\). Their combination defines
\[
O(\tau)
=
\begin{cases}
\dfrac{S(\tau)+J(\tau)}{2},
& \text{if deterministic targets are present},\\[7pt]
J(\tau),
& \text{otherwise}.
\end{cases}
\]
Thus, \(S\) measures requested concrete results, while \(J\) evaluates whether the response as a whole answers the query with the required scope and qualifications.

\textcolor{jcolour}{\textbf{Citation quality.}} Let \(\mathcal{P}_{\tau}\) be the record identifiers cited in the final answer, including invalid or unobserved identifiers; let \(\mathcal{H}_{\tau}\) be the records whose full text or a nonempty source snippet was delivered to generation during the trajectory; and let \(\mathcal{G}\) be the annotated supporting-record set. A cited record must be both observed and supported by the reference:
\[
C(\tau)
=
\frac{2\left|\mathcal{P}_{\tau}\cap\mathcal{H}_{\tau}\cap\mathcal{G}\right|}
{|\mathcal{P}_{\tau}|+|\mathcal{G}|}.
\]

\textcolor{jcolour}{\textbf{Trajectory retrieval quality.}} This quantity evaluates all records exposed to generation:
\[
T(\tau)
=
\frac{2\left|\mathcal{H}_{\tau}\cap\mathcal{G}\right|}
{|\mathcal{H}_{\tau}|+|\mathcal{G}|}.
\]
Both are computed on deduplicated record sets: repeated retrieval cannot increase the score, while irrelevant retrieval and unverifiable citation reduce precision. \(C\) is omitted when \(\mathcal{G}\) is empty, and \(T\) is used only when the task annotation defines \(\mathcal{G}\) as an exhaustive retrieval target.

Combining these signals, let \(\mathcal{A}_{\tau}\subseteq\{C,T\}\) denote the evidence terms applicable to trajectory \(\tau\), with \(q_C=C(\tau)\) and \(q_T=T(\tau)\). The total reward is defined as
\[
R_{\mathrm{WeLA}\text{-}\mathrm{R}}(\tau)
=
O(\tau)
\left[
1-
\sum_{k\in\mathcal{A}_{\tau}}
w_k\bigl(1-q_k(\tau)\bigr)
\right],
\qquad
w_k\geq 0,
\quad
\sum_{k\in\mathcal{A}_{\tau}}w_k\leq 1.
\]
An inapplicable term imposes no discount. Hence \(0\le R_{\mathrm{WeLA}\text{-}\mathrm{R}}(\tau)\le O(\tau)\le1\): evidence quality determines how much answer credit is retained, but cannot create positive reward when \(O(\tau)=0\).

\par\smallskip
\noindent\textcolor{jcolour}{\textbf{(2) Candidate-level objective: Evidence-role supervision.}}\par\nobreak\smallskip
\noindent Citation and retrieval quality evaluate a completed trajectory but do not identify the role of an individual candidate. For eligible candidates collected in online rollout batch \(b\), let \(\mathcal{D}^{(b)}_{\mathrm{role}}=\{(z_i,y_i)\}\), where \(z_i\) follows the decision-time visibility constraints in Section~\ref{subsec:evidence_governed_context_dynamics} and \(y_i\in\mathcal{Y}\) is the role label assigned by a frozen teacher. Let \(f_{\theta_b}(z_i)\) be the candidate representation produced by the current Actor backbone and let \(\phi_b\) parameterize the four-class evidence-role classifier. The representation is detached before classification-head optimization, giving
\[
\mathcal{L}^{(b)}_{\mathrm{role}}(\phi_b\mid\theta_b)
=
-\mathbb{E}_{(z_i,y_i)\sim\mathcal{D}^{(b)}_{\mathrm{role}}}
\left[
\log p_{\phi_b}\!\left(y_i\mid\operatorname{sg}\!\left[f_{\theta_b}(z_i)\right]\right)
\right],
\]
where \(\operatorname{sg}[\cdot]\) denotes stop-gradient. Thus, this step updates the evidence-role classification head but does not propagate its cross-entropy gradient into the Actor backbone.

\textcolor{jcolour}{\textbf{Alternating online optimization.}} Starting from the initial Actor and classification-head weights, each online batch follows three phases. First, the current Actor and evidence-role classifier collect trajectories together: the Actor generates investigation actions and the final answer, while the classifier predictions determine how candidate evidence enters the ledger and active context. Second, after trajectory scoring, eligible candidates receive frozen-teacher labels and \(\mathcal{L}^{(b)}_{\mathrm{role}}\) updates only the four-class head. Third, Group Relative Policy Optimization (GRPO)~\cite{shao2024deepseekmath} computes within-query advantages from \(R_{\mathrm{WeLA}\text{-}\mathrm{R}}\) and updates the Actor backbone and generation parameters through the sampled action and answer tokens. The next rollout batch therefore uses both the updated Actor \(\theta_{b+1}\) and the updated classification head \(\phi_{b+1}\). The objectives retain separate optimizers and gradient paths, but remain coupled across batches: the classifier changes the evidence context observed by the Actor, while GRPO updates the backbone representations used by the classifier in the next batch.

\section{Experiments}
\label{sec:experiments}

\subsection{Evaluation Setup}
\label{subsec:evaluation_setup}

\textcolor{jcolour}{Evaluation protocol.} We evaluate the harnesses on the WeTrace test set, using GPT-5.4~\cite{openai2026gpt54} with at most 15 agent steps. For the harness evidence-efficiency study, retrieval Evidence F1 compares the unique record identifiers delivered to the actor with the annotated supporting-record set; we report the macro average over tasks. Context cost is measured by the peak complete input to an LLM call, including system instructions, the query, the active history or state, and the current observation. Hidden compression calls are included when they are part of a harness's execution ledger. All budget-matched configurations use the same task suite.

\textcolor{jcolour}{Evaluation metrics.} We report six complementary metrics. Structured Accuracy uses a frozen blind extractor, given only the question, query time, and answer schema, to parse the final response; normalized fields are matched deterministically to the gold answer, with identity-aware one-to-one matching for lists. Semantic F1 decomposes the reference and prediction into subject- and time-bound keypoints, retains semantically aligned pairs with a fixed language model, and computes one-to-one matching F1. LLM Judge Score (LJS) uses a fixed GPT-5.4 judge~\cite{zheng2023llmjudge} to rate the complete response as incorrect, partially correct, or fully correct, mapped to \(\{0,0.5,1\}\). Like ALCE~\cite{gao2023alce}, we assess citation quality separately from answer correctness. Our Evidence F1 compares cited record IDs with annotated supporting records; a true positive must be valid and observed by the model, while invalid or unobserved citations remain false positives. Source Retrieval Macro-F1 (SR-MF1) evaluates runner-verified delivered records by source, whereas Source Selection Macro-F1 (SS-MF1) evaluates cited records by source. Both are macro-averaged across relevant sources on tasks whose gold evidence spans at least two sources. All results are unweighted means over their applicable task sets.

\textcolor{jcolour}{Reward and evidence-role classifier implementation.} We instantiate WeLA-R with evidence-retention weights \((w_C,w_T)=(0.2,0.1)\) and no admission-reward term. A frozen Qwen3-8B maps the actor's answer into deterministic fields for programmatic computation of \(S\), without access to their gold values, and separately scores the complete answer at three levels mapped to \(J\in\{0,0.5,1\}\). Citation \(C\) and trajectory retrieval \(T\) are computed over deduplicated record identifiers under the observed full-text-or-snippet criterion. Inapplicable evidence terms impose no discount, invalid or non-answer termination receives zero, and the resulting terminal reward satisfies \(0\le R_{\mathrm{WeLA}\text{-}\mathrm{R}}\le 0\le1\) without additional clipping or renormalization. The evidence-role classifier is a four-class head on the shared backbone and predicts each eligible candidate's role without generating admission tokens.

\subsection{Harness Evidence Efficiency}
\label{subsec:harness_evidence_efficiency}

\textcolor{jcolour}{Compared harnesses.} We compare five representative context-management regimes. Our legacy baseline follows the interleaved reasoning-and-acting loop of ReAct~\cite{yao2023react}, while retaining and truncating a monolithic state view. ACON compresses accumulated interaction history when the context grows beyond its operating limit~\cite{kang2025acon}. ACE instead evolves a reusable contextual playbook from prior trajectories~\cite{zhang2025ace}, whereas SCROLL externalizes interaction history into a programmatic, addressable environment~\cite{lin2026context}. In contrast, WeLA-H maintains a compact, role-aware evidence view whose contents are selectively activated for the current query. We first compare all five harnesses at their natural operating points and then examine evidence efficiency under matched hard context budgets. We use GPT-5.4 as the main model for all five harnesses; in WeLA-H, GPT-5.4 also generates evidence-role decisions in place of direct predictions from the evidence-role classifier.

\par\medskip
\noindent\begin{minipage}{\linewidth}
  \begin{minipage}[t]{0.485\linewidth}
    \centering
    \includegraphics[width=\linewidth,height=0.56\linewidth,keepaspectratio]{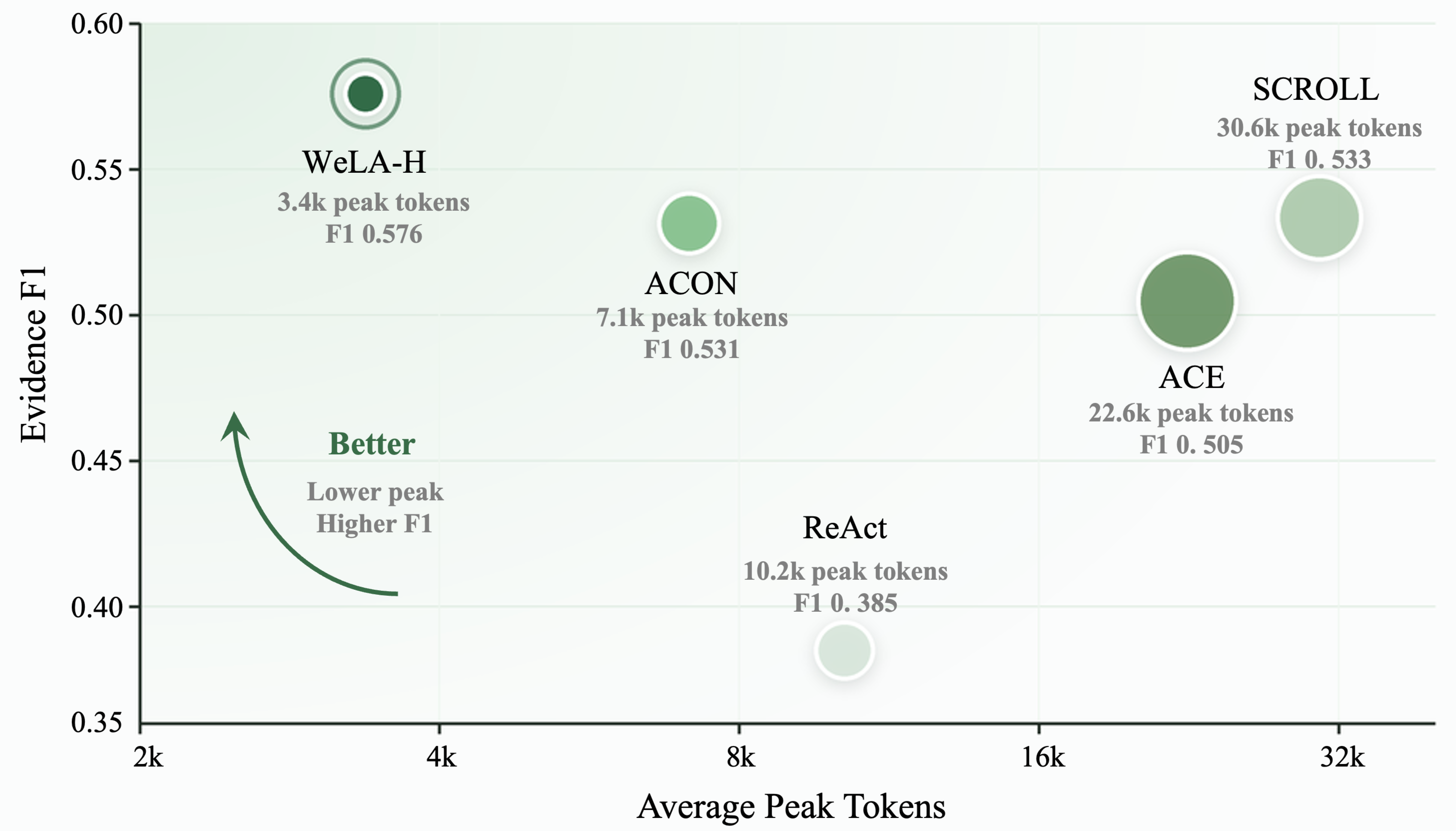}
    \captionof{figure}{Natural operating points of the five context-management harnesses. Each point reports Macro Evidence F1 against the average peak complete prompt at the harness's native context setting; upper-left is better, indicating stronger evidence recovery with fewer prompt tokens.}
    \label{fig:peak_vs_f1}
  \end{minipage}\hfill
  \begin{minipage}[t]{0.485\linewidth}
    \centering
    \includegraphics[width=\linewidth,height=0.56\linewidth,keepaspectratio]{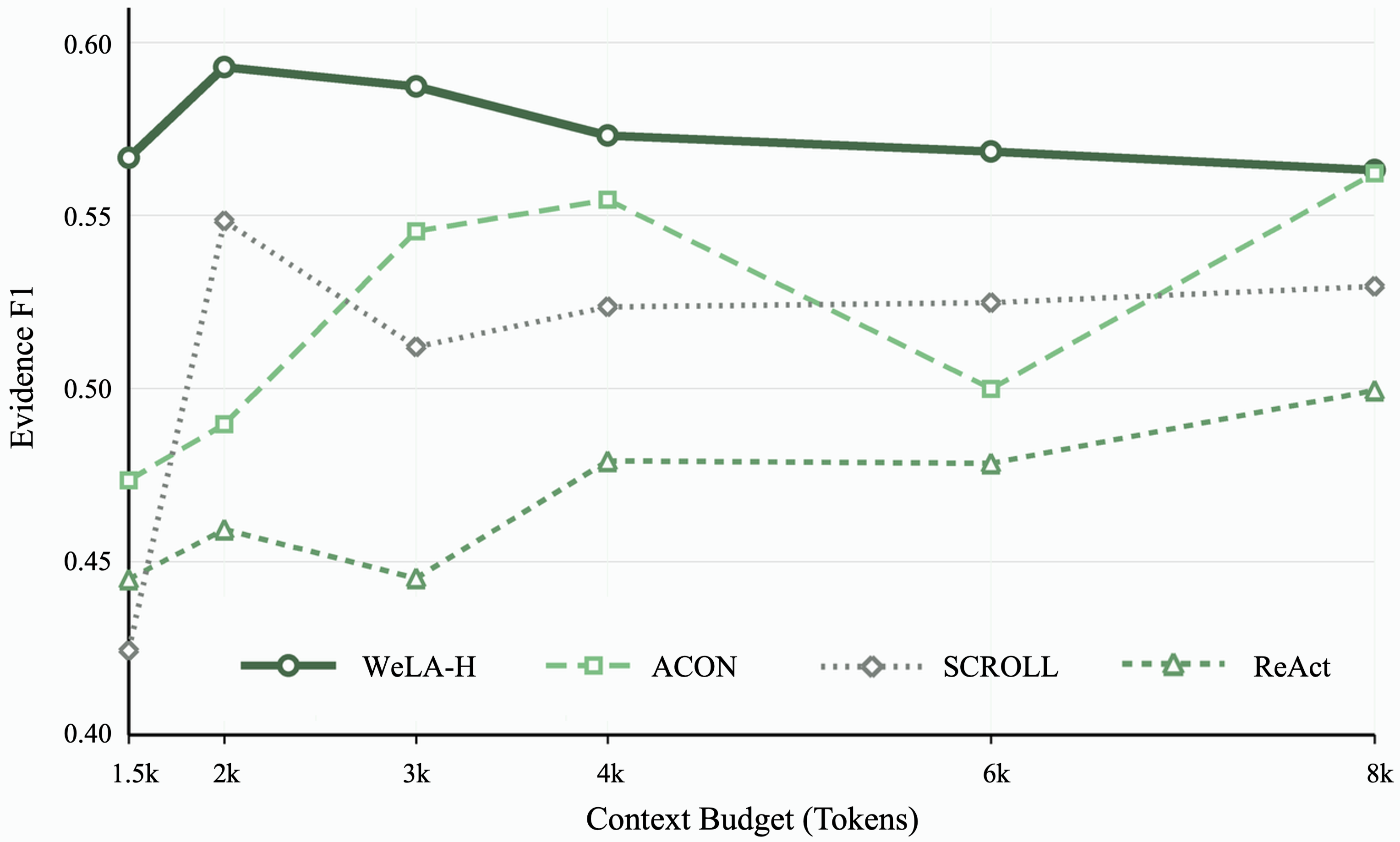}
    \captionof{figure}{Budget-matched Macro Evidence F1 for WeLA-H, ACON, SCROLL, and the legacy ReAct/state baseline under six hard context limits from 1,536 to 8,192 tokens. Each harness uses its native degradation mechanism when the next complete prompt would exceed the assigned limit; higher is better.}
    \label{fig:budget_compare}
  \end{minipage}
\end{minipage}\par\nobreak\medskip

\textcolor{jcolour}{Natural operating points.} At their native settings (Figure~\ref{fig:peak_vs_f1}), WeLA-H achieves the highest Macro Evidence F1 (0.5757) and the smallest average peak prompt (3,372 tokens). ACON scores 0.5314 at 7,125 tokens, ReAct 0.3849 at 10,206, ACE 0.505 at about 22.6K, and SCROLL about 0.5333 at 30,613. Relative to ACON, WeLA-H improves F1 by 0.0443 while reducing the average peak prompt by 52.7\%; relative to SCROLL, it achieves higher F1 with about 89\% fewer peak prompt tokens. Overall, WeLA-H recovers evidence more effectively without relying on the larger prompts used by the baselines.

\textcolor{jcolour}{Matched context budgets.} We next impose the same six hard context limits---1,536, 2,048, 3,072, 4,096, 6,144, and 8,192 tokens---on WeLA-H, ACON, SCROLL, and the legacy ReAct/state baseline. Each baseline uses its native degradation mechanism when the next complete prompt would exceed the limit: ACON compresses history, SCROLL contracts its addressable window, and the legacy state harness truncates its state view. As shown in Figure~\ref{fig:budget_compare}, WeLA-H achieves the highest Macro Evidence F1 at every tested budget. At 2K, for example, it reaches 0.5929, compared with 0.5484 for SCROLL, 0.4897 for ACON, and 0.4593 for the legacy baseline.

\textcolor{jcolour}{Short-context advantage.} With a 2K-token budget, WeLA-H achieves a Macro Evidence F1 of 0.5929, surpassing the scores of ACON (0.5622), SCROLL (0.5295), and the legacy baseline (0.4995) at 8K. Macro Evidence F1 combines evidence precision and recall, so this comparison reflects their joint performance rather than either measure alone. WeLA-H's F1 peaks at 2K and gradually declines to 0.5631 at 8K, whereas ACON and the legacy baseline reach their highest scores at 8K. These results highlight WeLA-H's ability to retrieve relevant evidence under tight context constraints.


\subsection{Comparison with Search-Augmented Reasoning Methods}
\label{subsec:sota_comparison}

\textcolor{jcolour}{Compared methods.} We compare WeLA with four representative reinforcement-learning approaches for search-augmented reasoning at two model scales, using Qwen3-1.7B and Qwen3-4B~\cite{qwen32025} as the shared backbone within each comparison. Search-R1 trains the model to interleave reasoning with multi-turn search using outcome-based reinforcement learning~\cite{jin2025searchr1}. ReSearch learns when and how to invoke search directly from task outcomes without supervised reasoning trajectories~\cite{chen2025research}. ZeroSearch replaces real search calls during training with an LLM-based retrieval simulator and curriculum learning~\cite{sun2025zerosearch}. StepSearch introduces step-wise PPO with fine-grained intermediate rewards for individual retrieval steps~\cite{wang2025stepsearch}. Across all compared methods, we use a frozen Qwen3-8B whenever training requires an answer-quality judge.

\begin{table*}[!h]
\caption{Comparison with search-augmented reasoning methods using the shared Qwen3-1.7B backbone. Metrics are defined in Section~\ref{subsec:evaluation_setup}. Higher is better for all metrics. The best result in each column is underlined.}
\label{tab:sota_comparison}
\centering
\scriptsize
\setlength{\tabcolsep}{3pt}
\begin{tabularx}{\linewidth}{@{}l *{6}{C}@{}}
\specialrule{\heavyrulewidth}{0pt}{0pt}
\rowcolor{jcolour!15}
Method (1.7B) & \mbox{Structured Acc. $\uparrow$} & \mbox{Semantic F1 $\uparrow$} & \mbox{LJS $\uparrow$} & \mbox{Evidence F1 $\uparrow$} & \mbox{SR-MF1 $\uparrow$} & \mbox{SS-MF1 $\uparrow$}\\
\specialrule{\lightrulewidth}{0pt}{0pt}
\rowcolor{gray!8} Search-R1 & 0.3303 & 0.0778 & 0.2818 & 0.1572 & 0.1769 & 0.1054\\
ReSearch & 0.3465 & 0.0540 & 0.2801 & 0.1623 & 0.2000 & 0.1169\\
\rowcolor{gray!8} ZeroSearch & 0.3042 & 0.0670 & 0.2694 & 0.1476 & 0.1605 & 0.0981\\
StepSearch & 0.3350 & 0.0607 & 0.2798 & 0.1591 & 0.1875 & 0.1157\\
\rowcolor{jcolour!15} WeLA & \underline{0.3817} & \underline{0.0815} & \underline{0.3877} & \underline{0.3217} & \underline{0.2166} & \underline{0.1674}\\
\specialrule{\heavyrulewidth}{1pt}{0pt}
\end{tabularx}
\end{table*}

\begin{table*}[!h]
\caption{Comparison with search-augmented reasoning methods using the shared Qwen3-4B backbone. Metrics are defined in Section~\ref{subsec:evaluation_setup}. Higher is better for all metrics. The best result in each column is underlined.}
\label{tab:sota_comparison_4b}
\centering
\scriptsize
\setlength{\tabcolsep}{3pt}
\begin{tabularx}{\linewidth}{@{}l *{6}{C}@{}}
\specialrule{\heavyrulewidth}{0pt}{0pt}
\rowcolor{jcolour!15}
Method (4B) & \mbox{Structured Acc. $\uparrow$} & \mbox{Semantic F1 $\uparrow$} & \mbox{LJS $\uparrow$} & \mbox{Evidence F1 $\uparrow$} & \mbox{SR-MF1 $\uparrow$} & \mbox{SS-MF1 $\uparrow$}\\
\specialrule{\lightrulewidth}{0pt}{0pt}
\rowcolor{gray!8} Search-R1 & 0.5611 & 0.0875 & 0.5268 & 0.2315 & 0.2118 & 0.2221\\
ReSearch & 0.5740 & \underline{0.0885} & 0.5163 & 0.2460 & 0.2205 & 0.2235\\
\rowcolor{gray!8} ZeroSearch & 0.5474 & 0.0795 & 0.4895 & 0.2415 & 0.2209 & 0.2086\\
StepSearch & 0.5510 & 0.0804 & 0.5291 & 0.2574 & 0.2403 & 0.2320\\
\rowcolor{jcolour!15} WeLA & \underline{0.6170} & 0.0877 & \underline{0.5598} & \underline{0.4250} & \underline{0.2944} & \underline{0.2756}\\
\specialrule{\heavyrulewidth}{1pt}{0pt}
\end{tabularx}
\end{table*}

\textcolor{jcolour}{Overall comparison.} Across both model scales (Tables~\ref{tab:sota_comparison} and~\ref{tab:sota_comparison_4b}), WeLA improves Structured Accuracy and LLM Judge Score over the evaluated baselines. The gains in Structured Accuracy indicate that the requested facts and values agree more closely with the reference answers, while the higher judge scores indicate that the responses are rated more favorably as a whole. WeLA also achieves the highest Semantic F1 at 1.7B and remains close to the best baseline at 4B (0.0877 vs. 0.0885). At both scales, these answer-quality gains are accompanied by improvements in evidence retrieval and citation.

\textcolor{jcolour}{Evidence and source quality.} Evidence F1 shows the largest absolute gain at both scales. Compared with the strongest baseline at each scale, WeLA raises Evidence F1 from 0.1623 to 0.3217 at 1.7B (98.2\% relative improvement) and from 0.2574 to 0.4250 at 4B (65.1\% relative improvement). WeLA also improves both source-level metrics at both scales. The gains in Source Retrieval Macro-F1 indicate that the records delivered to the model better match the annotated supporting records across sources, while the gains in Source Selection Macro-F1 show that this improvement extends to the records cited in the final answer.

\vspace{-6pt}
\subsection{Ablation Studies}
\label{subsec:ablation_studies}
\vspace{-6pt}

\textcolor{jcolour}{Reward-component ablation.} Table~\ref{tab:reward_ablation} compares four configurations of the WeLA-R trajectory reward with the Qwen3-1.7B backbone. Each row lists the included components: answer outcome \(O\), citation quality \(C\), and trajectory retrieval quality \(T\).

\begin{table*}[!h]
\caption{Ablation of the WeLA-R trajectory reward with the Qwen3-1.7B backbone. Metrics are defined in Section~\ref{subsec:evaluation_setup}. The best result in each column is underlined.}
\label{tab:reward_ablation}
\centering
\scriptsize
\setlength{\tabcolsep}{3pt}
\begin{tabularx}{\linewidth}{@{}l *{6}{C}@{}}
\specialrule{\heavyrulewidth}{0pt}{0pt}
\rowcolor{jcolour!15}
Reward configuration & \mbox{Structured Acc. $\uparrow$} & \mbox{Semantic F1 $\uparrow$} & \mbox{LJS $\uparrow$} & \mbox{Evidence F1 $\uparrow$} & \mbox{SR-MF1 $\uparrow$} & \mbox{SS-MF1 $\uparrow$}\\
\specialrule{\lightrulewidth}{0pt}{0pt}
\rowcolor{gray!8} \(O\) & \underline{0.4157} & \underline{0.0874} & \underline{0.4013} & 0.2527 & 0.1741 & 0.1383\\
\(O,C\) & 0.3674 & 0.0797 & 0.3344 & 0.3177 & 0.1710 & 0.1421\\
\rowcolor{gray!8} \(O,T\) & 0.3751 & 0.0801 & 0.3554 & 0.2135 & 0.1758 & 0.1375\\
\rowcolor{jcolour!15} \(O,C,T\) & 0.3817 & 0.0815 & 0.3877 & \underline{0.3217} & \underline{0.2166} & \underline{0.1674}\\
\specialrule{\heavyrulewidth}{1pt}{0pt}
\end{tabularx}
\end{table*}

The \(O\) configuration scores highest on the three answer-quality metrics, while \(O,C,T\) leads on all three evidence metrics. Compared with \(O\), the full configuration raises Evidence F1 from 0.2527 to 0.3217 and improves both source-level F1 scores, indicating closer alignment between the retrieved and cited records and the annotated evidence. The two partial configurations show different patterns. With \(O,C\), Evidence F1 remains close to the full configuration (0.3177), but Source Retrieval Macro-F1 is lowest (0.1710). With \(O,T\), Evidence F1 falls to 0.2135. This pattern is consistent with the distinct roles of the two terms: \(C\) scores final citations, while \(T\) scores the evidence delivered during the investigation.

\begin{wrapfigure}{r}{0.52\linewidth}
  \centering
  \includegraphics[width=\linewidth]{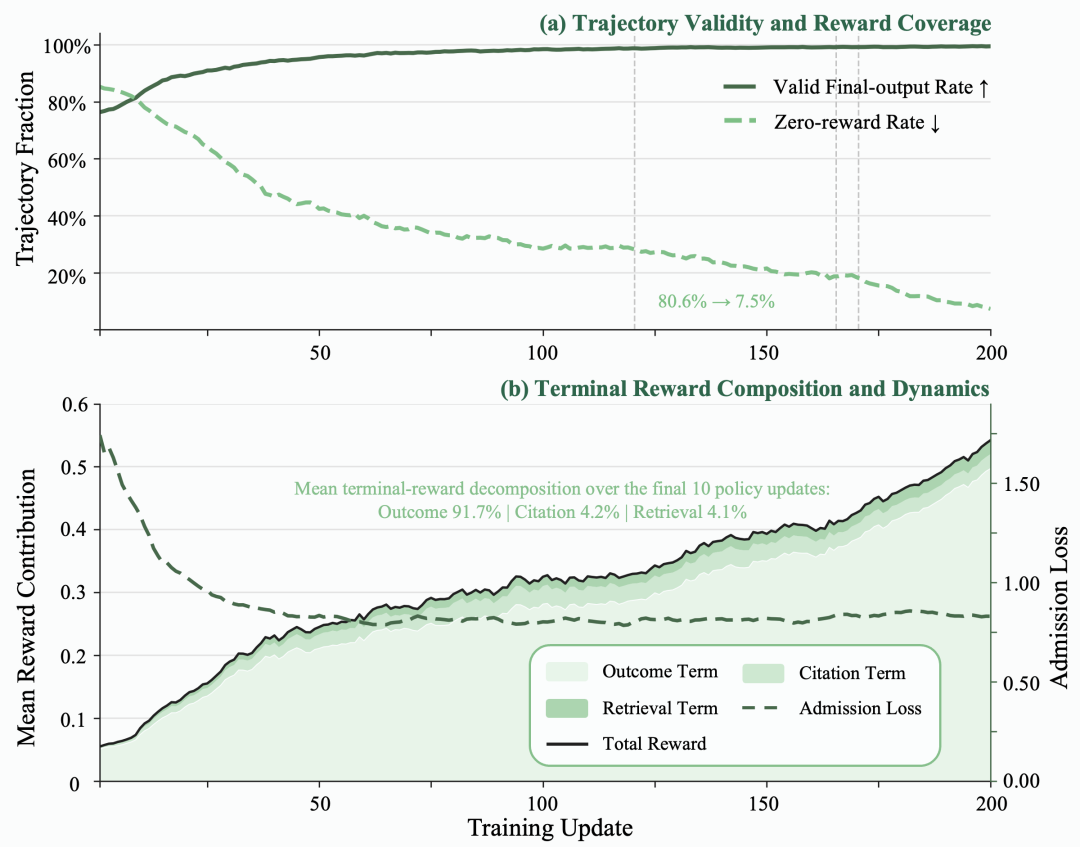}
  \caption{WeLA-R training dynamics. (a) Fractions of trajectories with a valid final output and with zero terminal reward. (b) Mean terminal reward and its outcome, citation, and retrieval contributions (left axis), shown alongside the evidence-role classification loss (right axis). The admission loss is not part of the terminal reward.}
  \label{fig:reward_visual}
  \vspace{-6pt}
\end{wrapfigure}

\textcolor{jcolour}{Training dynamics.} Figure~\ref{fig:reward_visual} tracks rollout validity, terminal reward, and the separately optimized evidence-role classification loss.

\par\Needspace*{0.52\textheight}
Figure~\ref{fig:reward_visual}(a) separates valid termination from earning reward. The valid final-output rate approaches 100\% relatively early, but the zero-reward rate continues to fall, from 80.6\% to 7.5\% over training. This divergence matters because a valid answer can still receive zero reward: it must earn positive outcome credit, which retrieval or citation quality alone cannot supply. Once valid termination is routine, the continued decline therefore reflects more rollouts earning credit under the answer evaluator, rather than simply more rollouts reaching the required output format.

In Figure~\ref{fig:reward_visual}(b), mean terminal reward continues to rise after output validity levels off. The mean is the product of the fraction of rollouts with positive reward and their mean reward. The decline in zero-reward rollouts in panel (a) shows that the first factor continues to improve after valid termination approaches saturation. Across the final ten policy updates, the outcome, citation, and retrieval terms contribute 91.7\%, 4.2\%, and 4.1\% of realized terminal reward, respectively. The outcome term dominates the logged reward, but the reward ablation in Table~\ref{tab:reward_ablation} shows that adding both evidence terms raises Evidence F1 from 0.2527 to 0.3217, while Structured Accuracy falls from 0.4157 to 0.3817.

The evidence-role classification loss drops steeply early in training and then changes little while terminal reward continues to improve. These curves track different objectives: the evidence-role classifier learns from teacher-labeled candidates in the current rollouts, whereas GRPO updates the Actor using rewards from complete trajectories. The loss is measured on successive online batches, where both the evidence encountered and its shared-backbone representations can change between updates.

\textcolor{jcolour}{Policy optimization comparison.} Table~\ref{tab:policy_optimization} compares five policy optimization algorithms for WeLA-R: CISPO~\cite{minimax2025minimaxm1}, REINFORCE++~\cite{hu2025reinforcepp}, SAPO~\cite{gao2025sapo}, GSPO~\cite{zheng2025gspo}, and GRPO~\cite{shao2024deepseekmath}. The GRPO row corresponds to the Qwen3-1.7B WeLA result in Table~\ref{tab:sota_comparison}.

\begin{table*}[!h]
\caption{Comparison of policy optimization algorithms for WeLA-R. Metrics are defined in Section~\ref{subsec:evaluation_setup}. The best result in each column is underlined.}
\label{tab:policy_optimization}
\centering
\scriptsize
\setlength{\tabcolsep}{3pt}
\begin{tabularx}{\linewidth}{@{}l *{6}{C}@{}}
\specialrule{\heavyrulewidth}{0pt}{0pt}
\rowcolor{jcolour!15}
Policy optimizer & \mbox{Structured Acc. $\uparrow$} & \mbox{Semantic F1 $\uparrow$} & \mbox{LJS $\uparrow$} & \mbox{Evidence F1 $\uparrow$} & \mbox{SR-MF1 $\uparrow$} & \mbox{SS-MF1 $\uparrow$}\\
\specialrule{\lightrulewidth}{0pt}{0pt}
\rowcolor{gray!8} CISPO~\cite{minimax2025minimaxm1} & 0.3644 & 0.0832 & 0.3346 & 0.2836 & 0.2178 & 0.1526\\
REINFORCE++~\cite{hu2025reinforcepp} & \underline{0.3873} & \underline{0.0863} & 0.3436 & 0.3159 & \underline{0.2301} & \underline{0.1840}\\
\rowcolor{gray!8} SAPO~\cite{gao2025sapo} & 0.3614 & 0.0804 & 0.3585 & 0.2821 & 0.2059 & 0.1499\\
GSPO~\cite{zheng2025gspo} & 0.3761 & 0.0795 & 0.3518 & 0.3132 & 0.2064 & 0.1592\\
\rowcolor{jcolour!15} GRPO~\cite{shao2024deepseekmath} & 0.3817 & 0.0815 & \underline{0.3877} & \underline{0.3217} & 0.2166 & 0.1674\\
\specialrule{\heavyrulewidth}{1pt}{0pt}
\end{tabularx}
\end{table*}

GRPO achieves the highest LLM Judge Score (0.3877) and Evidence F1 (0.3217), and ranks second in Structured Accuracy (0.3817). REINFORCE++ leads on Structured Accuracy, Semantic F1, and both source-level metrics. We use GRPO for WeLA-R because it leads on both judge-rated answer quality and record-level citation quality in this comparison, despite not leading on the source-level metrics.

\finishwrapfigure
\noindent\begin{minipage}{\linewidth}
  \textcolor{jcolour}{Answer reward and evidence-role learning.} Final evaluation scores alone make it difficult to see when answer rewards improve or how the evidence-role classifier learns to assign roles. To examine these dynamics, we track the native answer-quality rewards of WeLA and Search-R1 on Qwen3-1.7B and Qwen3-4B. For WeLA, we also track the evidence-role classifier's cross-entropy and top-1 agreement with teacher labels on candidates from the current rollouts as the Actor is optimized with GRPO.

  \par\medskip\centering
  \includegraphics[width=\linewidth]{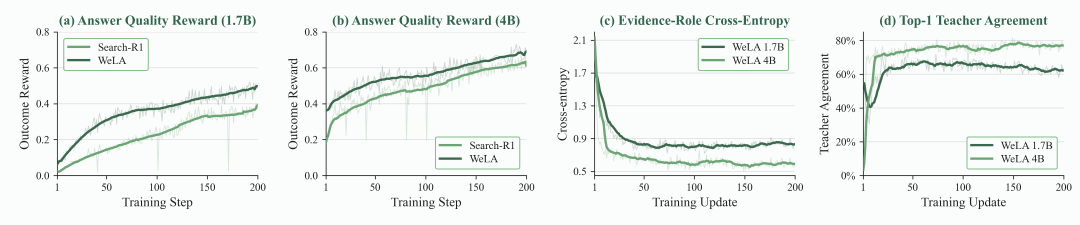}
  \captionof{figure}{Answer-quality reward and evidence-role learning during training. (a,b) WeLA and Search-R1 at 1.7B and 4B, using each method's native answer-quality reward. (c,d) Evidence-role classifier cross-entropy and top-1 agreement with teacher labels on current rollout candidates, measured before each head update.}
  \label{fig:reward_and_evidence_role_learning}

  \par\medskip\raggedright
  In Figure~\ref{fig:reward_and_evidence_role_learning}(a,b), WeLA attains higher logged reward early at both model sizes. At update 200, the observed reward is 0.498 versus 0.393 for 1.7B and 0.692 versus 0.612 for 4B. In panels (c,d), the evidence-role classifier's cross-entropy falls and its agreement with teacher labels rises early in both runs. This shows that the head increasingly matches teacher labels on the evidence encountered during training, under a supervision objective separate from GRPO's Actor updates.
\end{minipage}\par\medskip

\section{Positioning Against Existing Approaches}
\label{sec:positioning}

We position WeLA along three lines of prior work: personal data understanding and social traces, retrieval and memory mechanisms for LLM agents, and benchmarks and synthetic data for multi-hop reasoning. These comparisons clarify three aspects of evidence-grounded personal understanding: what constitutes a verifiable claim, how the agent keeps its evidence available under a context budget, and how those capabilities can be evaluated without releasing original personal records.

\subsection{Personal Data Understanding and Social Traces}

Lifelogging and personal informatics have examined how people record, organize, and reflect on their activities over time. MyLifeBits explored a personal database that could store diverse digital traces across a person's lifetime~\cite{gemmell2006mylifebits}. Personal informatics research characterized how people collect and integrate self-tracking data, reflect on it, and act on what they learn~\cite{li2010stage}. In these settings, the archive supports record keeping and reflection; the emphasis is on how people manage and use their own data.

Digital traces also provide signals for reasoning about social relationships. Research on weak ties established their importance in social networks~\cite{granovetter1973strength}, and subsequent computational work used social media interactions to predict tie strength~\cite{gilbert2009predicting}. PersonaBench brings personal data into model evaluation by testing whether models can use synthetic private user data to answer personalization questions~\cite{tan2025personabench}. These studies address different uses of personal traces, from estimating a property of a relationship to answering a question about a user.

WeLA treats long-term WeChat traces as connected evidence for answering a specific query, rather than as a static profile, an archive for browsing, or a collection of aggregates. A claim about a relationship, for example, may draw on private chats, group co-presence, red packets, transfers, Moments interactions, and shared events rather than on chat frequency alone. It must also account for records that challenge the interpretation when such records are available. The resulting claim is scoped to the relevant people and time period and linked to its sources and individual records so that it can be checked.

\subsection{Retrieval, Context, and Memory for LLM Agents}

Retrieval-augmented generation grounds language model outputs in external information~\cite{lewis2020rag}. ReAct interleaves reasoning and action, allowing a model to use tools during problem solving rather than relying on the initial input alone~\cite{yao2023react}. Self-RAG learns when to retrieve and uses self-reflection to critique retrieved passages and generated outputs~\cite{asai2024selfrag}. For personal queries, these mechanisms provide ways to obtain new observations as the investigation develops; the question of which observations to retain in the active context remains separate.

Increasing the context window gives a model room for more observations, but does not guarantee that it will use them reliably, particularly when relevant information appears in the middle of a long input~\cite{liu2024lost}. Memory systems address a different aspect of the problem: MemGPT manages information across memory tiers~\cite{packer2023memgpt}, while A-MEM explores adaptive organization of agent memories~\cite{xu2025amem}. Work on long-horizon agents also examines how to compress accumulated observations and actions~\cite{kang2025acon}. Recursive Language Models keep long inputs in an external environment and inspect selected portions programmatically~\cite{zhang2025rlm}. WikiTrace links lessons from completed tasks back to their original trajectories for inspection in later tasks~\cite{lee2026wikitrace}. SCROLL maintains a general-purpose session event log and lets the agent recover evicted history by stable address~\cite{lin2026context}.

WeLA-H likewise keeps inactive records recoverable, but organizes them as evidence for the current query. It uses the active context as a bounded view of this evidence ledger, selecting entries by role. As the investigation proceeds, it acquires and registers new observations, then admits and activates evidence cards according to the current query and context budget. Records that are not active remain accessible by stable address, so the agent can recover source records or revisit counter-evidence without keeping them in every model input. The ledger can also retain computations, failed attempts, and provisional claims for audit. The distinction is between what the model needs to see now and what must remain available to check or revise a conclusion later.

\subsection{Multi-Hop Benchmarks and Synthetic Personal Worlds}

HotpotQA evaluates whether a model can combine evidence from multiple documents and identify supporting facts~\cite{yang2018hotpotqa}. MemoryAgentBench tests whether agents can retain and use information as interactions accumulate~\cite{hu2025memoryagentbench}. LoCoMo generates long conversations grounded in personas and temporal event graphs~\cite{maharana2024locomo}, while LongMemEval tests reasoning across sessions and time in user--assistant histories~\cite{wu2025longmemeval}. WeTrace instead asks agents to combine linked personal records across sources and time periods, extending evidence beyond dialogue history.

Synthetic data can provide a substitute when original records are difficult to release, as in Synthea for healthcare records~\cite{walonoski2018synthea}. For multi-hop reasoning and retrieval evaluation, PhantomWiki generates a new, internally consistent synthetic corpus on demand~\cite{gong2025phantomwiki}. Closest to WeTrace, LifeBench uses real-world priors to simulate longitudinal activities and generate multi-source personal traces~\cite{cheng2026lifebench}. It creates questions during simulation and supplements the generated records where needed to support them. WeTrace instead fixes the corpus before task construction and derives tasks and record-level evidence annotations from closed evidence subgraphs.

WeTrace uses anonymized aggregate statistics derived from private WeChat data only as distributional priors. All released users, contacts, events, records, and tasks are synthetic. The corpus for each personal world is fixed before task construction, and tasks are derived from graph-structured evidence dependencies linking people, events, time windows, sources, and supporting or challenging records. The resulting tasks evaluate not only answer correctness but also recovery of the intended evidence subgraph, coverage of required sources, and preservation of record-level provenance. They also test whether the agent accounts for contradictory signals and qualifies its conclusion when evidence is insufficient.

Taken together, these comparisons distinguish the task, the runtime, and the evaluation. WeLA asks what can be concluded about a specific query from long-term, multi-source records; WeLA-H limits the evidence shown to the model without discarding its audit trail; and WeTrace makes it possible to evaluate answers and their supporting evidence against a fixed synthetic corpus.

\section{Limitations and Future Work}
\label{sec:limitations}

This study establishes WeLA as a framework for evidence-grounded personal understanding within individual tasks. Future work will extend this framework in three directions: proactive on-device discovery and recommendation, grounding tool-mediated actions in evidence, and maintaining evidence and task state across sessions.

\textcolor{jcolour}{Proactive on-device discovery and recommendation.} The current system analyzes personal records in response to a user query. Future work will investigate how WeLA can incrementally analyze user-authorized local records under a limited energy budget to better model the user's preferences, routines, and priorities. This also calls for an on-device memory system that keeps the user model up to date: it should distinguish lasting preferences from temporary needs, revise its inferences as new evidence arrives, and retire information that is no longer relevant. The updated model would support proactive recommendations grounded in local evidence, such as surfacing relevant information or suggesting a timely next step without waiting for an explicit query.

\textcolor{jcolour}{From evidence-grounded understanding to tool-mediated action.} The current tasks mainly require the agent to retrieve, organize, and interpret personal evidence before producing an answer. In realistic personal-agent scenarios, however, understanding is often only an intermediate step toward action. A user may ask the agent to compare schedules before arranging a meeting, identify an unusual expense before modifying a budget, or summarize a relationship history before drafting and sending a message. Such tasks require coordinated use of calendars, messaging, payments, navigation, file management, and other personal tools. Extending WeLA to these settings requires representing not only the evidence supporting an interpretation, but also the evidence needed to determine whether an action is appropriate, authorized, and safe. Future work will extend the evidence state with action preconditions, permission boundaries, anticipated side effects, user-confirmation requirements, execution receipts, and post-action verification. This extension would connect each tool call to the evidence that justifies it while supporting interruption, rollback, and recovery when an action fails or produces consequences that differ from the agent's plan.

\textcolor{jcolour}{From bounded evidence programs to long-horizon agency.} Although WeTrace contains synthetic longitudinal personal records, the evidence programs evaluated in the current study remain bounded: each task has a finite dependency structure, and the harness experiments allow at most 15 agent steps. The demonstrated context efficiency within individual tasks provides a foundation for extending the evidence-state mechanism to activities that span days, weeks, or multiple interaction sessions. Long-horizon personal agents must retain unresolved goals, resume interrupted workflows, incorporate newly arriving records, revise earlier conclusions when circumstances change, and prevent retrieval or tool-use errors from accumulating across extended trajectories. Future work will study persistent evidence ledgers shared across sessions, hierarchical decomposition of long-running goals, temporal validity and expiration of evidence, delayed and event-triggered tool execution, checkpointing and recovery, and policies for deciding when previously registered evidence must be refreshed. Evaluation should consequently expand beyond per-task answer quality and Evidence F1 to measure long-horizon goal completion, cross-session state consistency, recovery from intermediate failures, stale-evidence detection, cumulative tool cost, and the correctness of actions taken over time.

\section{Conclusion}
\label{sec:conclusion}

We presented WeLA, a framework for reasoning over long-term personal records under a limited context budget while keeping the evidence behind each claim recoverable and verifiable. WeLA-H uses the evidence-role classifier to select evidence for a compact working context and preserves access to source records through an addressable ledger. WeLA-R combines an outcome-gated trajectory reward for evidence-grounded generation, which jointly evaluates answer outcomes, verifiable citations, and trajectory-level retrieval quality, with a separate objective for training the evidence-role classifier. WeTrace supports training and evaluation at scale with 238 synthetic personal worlds, 785K records across five sources, and 38K tasks with annotated evidence dependencies. In a matched-budget comparison, WeLA-H achieves 8.1\% higher Macro Evidence F1 than the strongest baseline. Across the evaluated model scales, WeLA achieves a 26.8\% average relative improvement across six metrics spanning answer quality and evidence grounding, compared with the strongest same-backbone baseline for each metric at each scale. These results show that WeLA can recover relevant evidence under a tight context budget and produce answers that are more accurate and better supported by traceable evidence.
\bibliography{paper-refs}








\end{document}